\documentclass{article}
\usepackage{iclr2027_conference,times}

\usepackage{amsmath,amsfonts,bm}

\def\eqref#1{equation~\ref{#1}}
\def\1{\bm{1}}

\DeclareMathAlphabet{\mathsfit}{\encodingdefault}{\sfdefault}{m}{sl}
\SetMathAlphabet{\mathsfit}{bold}{\encodingdefault}{\sfdefault}{bx}{n}

\usepackage{hyperref}
\usepackage{url}
\usepackage{booktabs}
\usepackage{graphicx}
\usepackage{amsmath}
\usepackage{microtype}
\usepackage{array}
\usepackage{capt-of}
\usepackage[section]{placeins}

\title{When Does Fine-Tuning Help Tabular Foundation Models?}

\author{Justin Eduard Hulha$^{1}$, Alexander Möllers$^{1,2}$ \\
$^{1}$Machine Learning Group, Technical University of Berlin \quad $^{2}$BIFOLD, Berlin \\
\texttt{justin.hulha@campus.tu-berlin.de}, \texttt{a.moellers@tu-berlin.de}}
\iclrfinalcopy
\hypersetup{pdftitle={When Does Fine-Tuning Help Tabular Foundation Models?},pdfauthor={Justin Eduard Hulha, Alexander Möllers},pdfsubject={Preprint},pdfkeywords={tabular foundation models, fine-tuning, TabPFN, TabICL, Mitra}}

\begin{document}

\maketitle
\lhead{Preprint}

\begin{abstract}
Tabular foundation models have brought transformer-based deep-learning capabilities to the domain of tabular data, which is ubiquitous across industry and science. We investigate when these tabular foundation models benefit from weight updates through full supervised fine-tuning (SFT). Fine-tuning is the standard way to adapt foundation models, but for TFMs it is unclear whether it is worth the extra compute, especially for the newest models. We therefore evaluate eight tabular learners (TabPFNv2, TabPFN-2.5, TabPFN-3, TabPFN-3.5, TabPFN-3.5-Fast, TabICLv2, Mitra and Mitra-v2) with and without prior fine-tuning across 55 classification and regression datasets. Fine-tuning improves performance slightly to moderately on most datasets for all models. The clearest overall gains are observed for Mitra and TabPFNv2, while the gains of the newer TabPFN models are smaller and mostly limited to multiclass and regression tasks. With fine-tuning, the permissively licensed TabICLv2 and TabPFNv2 become more competitive, while the non-commercial TabPFN-3.5 remains ahead. However, gains vary strongly between datasets and every model also loses performance on some of them. Fine-tuning is thus a useful complement to ICL, but its benefit should be checked on validation data for each model and dataset. We release the code, configurations and per-run results at \url{https://github.com/hujuDev/tfm-finetuning}.
\end{abstract}

\section{Introduction}
Tabular foundation models (TFMs) \citep{bommasaniOpportunitiesRisksFoundation2021} such as TabPFN, TabICL and Mitra have become the de-facto standard for tabular prediction tasks and often outperform gradient-boosted decision trees \citep{ericksonTabArenaLivingBenchmark2025}, which earlier benchmarks usually found to be stronger than deep learning on tabular data \citep{shwartz-zivTabularDataDeep2022,grinsztajnWhyTreebasedModels2022,borisovDeepNeuralNetworks2024,mcelfreshWhenNeuralNets2024}. These models learn their inference procedure across many synthetic tasks and then apply it to a target dataset through in-context learning (ICL), which is a paradigm where a model receives labeled rows as context and predicts the labels for unlabeled query rows without updating its weights \citep{brownLanguageModelsAre2020,gargWhatCanTransformers2022,mullerTransformersCanBayesianInference2022,hollmannTabPFNTransformerThat2023,hollmannAccuratePredictionsSmall2025,quTabICLTabularFoundation2025,zhangMitraMixedSynthetic2025}. While using TFMs with ICL without fine-tuning is compute-friendly and easy to use, the lack of gradient updates also means that the model cannot adapt its internal representations to the target dataset. 

Supervised fine-tuning (SFT) allows for the creation of task-specific models by updating the weights of a pretrained TFM on the target training data \citep{devlinBERTPretrainingDeep2019}, but existing evidence does not yield a clear conclusion on whether SFT improves predictive performance. \citet{rubachevFinetuningTabularFoundation2025} find full fine-tuning to be the most practical way to adapt TabPFNv2, improving accuracy on almost all of their datasets by helping the model weight relevant context examples, while \citet{tannaExploringFineTuning2026,tannaTabTuneUnifiedLibrary2025} argue that SFT is highly model- and data-dependent and that full SFT can often hurt accuracy or calibration, especially in low-data or heterogeneous settings. Furthermore, no study has investigated the behavior of more recent tabular foundation models (e.g. TabPFN-3.5, Mitra-v2) under fine-tuning. 

To address this, our paper contributes an empirical comparison of ICL performance with and without prior SFT across eight TFMs and 55 classification and regression datasets. Under an identical protocol, we determine how much full fine-tuning improves on ICL for each model, how this benefit changes for more capable models and how fine-tuned, permissively licensed models compare with non-commercial models.

\section{Experimental Setup}
\label{sec:setup}
\paragraph{Datasets and models.} TabArena \citep{ericksonTabArenaLivingBenchmark2025} is the primary dataset source. We use its 51 curated datasets, and four additional OpenML \citep{vanschorenOpenMLNetworkedScience2014} datasets (\texttt{covertype}, \texttt{sylva\_prior}, \texttt{satimage} and \texttt{segment}) to broaden the domain coverage to environmental and remote-sensing datasets. In total, these 55 datasets consist of 31 binary-classification, 11 multiclass-classification and 13 regression tasks. The TFMs included in our analysis are TabPFNv2 \citep{hollmannAccuratePredictionsSmall2025}, TabPFN-2.5 \citep{grinsztajnTabPFN25AdvancingState2025}, TabICLv2 \citep{quTabICLv2BetterFaster2026}, Mitra \citep{zhangMitraMixedSynthetic2025}, TabPFN-3 \citep{grinsztajnTabPFN3TechnicalReport2026}, TabPFN-3.5 and its smaller variant TabPFN-3.5-Fast \citep{jagerTabPFN35TechnicalReport2026} and Mitra-v2 \citep{taoMitraV2TechnicalReport2026}, all of which officially support supervised fine-tuning.

\paragraph{Evaluation Protocol.} We analyze how the performance of a model on a specific dataset changes with and without prior fine-tuning on the training partition of that dataset.
To keep the cross-model comparison fair, we apply a shared preprocessing protocol that replaces missing and infinite numeric values with the corresponding training-column mean and encodes categorical values as integers. Datasets with fewer than 2,500 rows use all three folds from TabArena's predefined three-fold partitioning, while for datasets with at least 2,500 rows, we use a single train--test split. For every selected split, we then conduct training on three seeds, which leads to 9 runs per model for each small and 3 for each larger dataset.
For fine-tuning, we further partition $D_{\mathrm{train}}$ into a 90\% training subset $D_{\mathrm{train\text{-}ft}}$ and a 10\% validation subset $D_{\mathrm{val\text{-}ft}}$. 
The fine-tuning hyperparameters follow the defaults of the official TabPFN and TabICL fine-tuning implementations (Appendix~\ref{app:hyperparameters}), except that we train for 100 epochs without early stopping, after which we evaluate the checkpoint with the best validation score on $D_{\mathrm{test}}$. Comparing this checkpoint with the final one shows whether performance degrades late in training (Appendix~\ref{app:late}).
At test time, $D_{\mathrm{train}}$ including validation rows serves as the ICL context pool, capped at 50,000 rows as in TabPFN's fine-tuning implementation.

\paragraph{Evaluation Metrics.} The primary metrics used to evaluate performance for each task type follow the TabArena benchmark \citep{ericksonTabArenaLivingBenchmark2025}: ROC-AUC for binary classification, log-loss for multiclass classification and RMSE for regression. To compare results across datasets, we define a \emph{normalized score} relative to the best result on each dataset. For a raw metric value $m$ and the best observed value $m^{\mathrm{best}}$ on the same dataset across all models and both methods (ICL and SFT), it is $N=m/m^{\mathrm{best}}$ for a higher-is-better and $N=m^{\mathrm{best}}/m$ for a positive lower-is-better metric, so that $N=1$ marks the best result. Further, we define the \emph{fine-tuning gain} over ICL as $G=m^{\mathrm{SFT}}-m^{\mathrm{ICL}}$ for ROC-AUC and $G=\log(m^{\mathrm{ICL}}/m^{\mathrm{SFT}})$ for log-loss and RMSE, so that positive values indicate that fine-tuning improves performance over ICL. Scores and gains are averaged over all runs for a given dataset.

\section{Results}
\begin{figure}[!t]
\centering
\includegraphics[width=\linewidth]{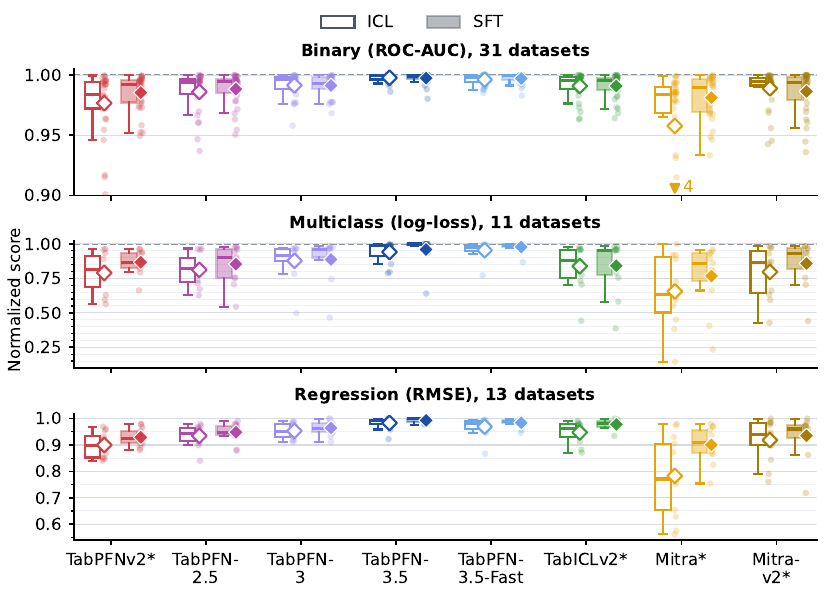}
\caption{\textbf{Normalized score distributions} by task type, higher is better. Points represent datasets, diamonds indicate means and boxes show quartiles. Models with weaker ICL performance gain more from fine-tuning. The largest gains occur on multiclass and regression datasets. On regression, fine-tuned TabICLv2 comes close to TabPFN-3.5 without fine-tuning (mean normalized score 0.978 against 0.984). *Permissively licensed weights.}
\label{fig:scores}
\end{figure}

\paragraph{Fine-tuning improves performance on most datasets across all models.}
Figure~\ref{fig:scores} compares normalized scores grouped by task type. On binary classification datasets, all eight models achieve mean normalized scores close to 1 under ICL, with fine-tuning further narrowing the small remaining performance gap of TabPFNv2 and Mitra relative to the other models. For multiclass classification, fine-tuning improves mean performance of all models. The gains are largest for Mitra (0.656 to 0.767) and TabPFNv2 (0.790 to 0.867) while TabICLv2's score barely changes (0.838 to 0.842). The strongest ICL models, TabPFN-3.5 and TabPFN-3.5-Fast, also improve from 0.941 to 0.960 and 0.954 to 0.978, respectively. For regression, fine-tuning raises the mean score of every model, but unlike for classification, TabICLv2 gains significantly from a mean normalized score of 0.948 to 0.978.

Beyond the means, fine-tuning raises the median score of every model on multiclass and regression tasks and narrows the interquartile range for all but TabPFN-2.5 on multiclass tasks, so that fewer datasets score far below the best observed result. On multiclass tasks, however, it lowers the weakest score of four models, for example from 0.789 to 0.640 for TabPFN-3.5 and all other models also show declines on some datasets. This demonstrates that, even though fine-tuning improves performance overall, not every model--dataset combination benefits from it. Validation-based checkpoint selection improves results for every model, but does not eliminate these losses (Table~\ref{tab:late}). Appendix~\ref{app:datasets} lists the per-dataset results (Figure~\ref{fig:gains}) and Appendix~\ref{app:late} compares the gains across metrics (Figure~\ref{fig:metrics}) and relates them to dataset characteristics, which shows no consistent pattern beyond stronger gains with increasing dataset size (Figure~\ref{fig:features}). 

\begin{figure}[!t]
\centering
\includegraphics[width=\linewidth]{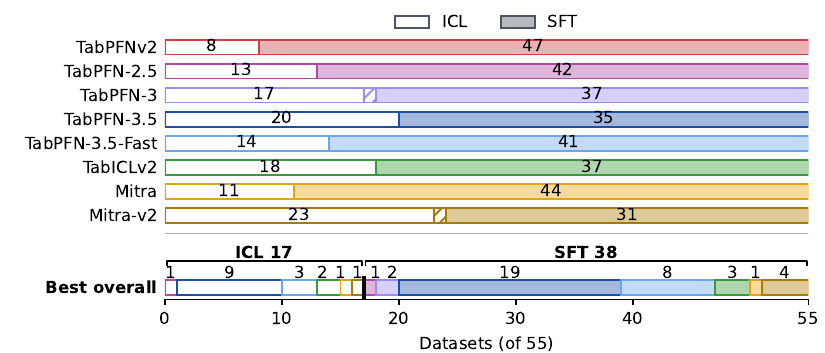}
\caption{\textbf{ICL versus SFT wins.} The first eight bars count the datasets on which each method performs better within the same model. The final bar shows which model achieves the best result on each dataset and whether it uses fine-tuning. SFT outperforms ICL on most datasets for every model, though less often for the more capable models.}
\label{fig:wins}
\end{figure}

\paragraph{Fine-tuning gains decrease as TFMs become more capable.}
The largest gains from SFT are observed for models with weaker ICL performance, so gains generally shrink with each generation of TFMs. The earliest models we evaluated, Mitra and TabPFNv2, start from the lowest scores before fine-tuning (mean normalized scores of 0.856 and 0.921, respectively) and show the clearest overall gains (mean normalized gains of $+0.063$ and $+0.027$). The subsequent generation, TabPFN-2.5 and TabICLv2 has stronger pure ICL performance (0.939 and 0.950) and gains less from fine-tuning ($+0.013$ and $+0.008$). The newest models, TabPFN-3, TabPFN-3.5 and TabPFN-3.5-Fast, already score highest among all non-fine-tuned models (0.960, 0.983 and 0.982) and gain the least from fine-tuning ($+0.004$, $+0.006$ and $+0.009$). Mean ranks show the same ordering, with no change larger than the critical difference (Figure~\ref{fig:cd}). Mitra-v2 follows the same pattern, as its much stronger ICL performance than Mitra (0.934 against 0.856) leaves a smaller gain ($+0.015$). For the three newest TabPFN models, the gains concentrate on multiclass ($+0.009$, $+0.019$ and $+0.024$) and regression tasks ($+0.011$, $+0.010$ and $+0.015$). While mean improvements through SFT on the frontier models are low, individual datasets can still have considerable gains. For example, fine-tuning lowers the log-loss of TabPFN-3.5 on \texttt{satimage} by 16\% and its RMSE on \texttt{airfoil\_self\_noise} by 6\% (Tables~\ref{tab:datasets-multiclass} and~\ref{tab:datasets-regression}), with even larger reductions for TabPFN-3.5-Fast (23\% and 9\%). Across all sixteen model--method combinations, a fine-tuned model achieves the best observed result on 38 of 55 datasets (Figure~\ref{fig:wins}); fine-tuned TabPFN-3.5 alone does so on 19 datasets, compared with 9 for TabPFN-3.5 without fine-tuning. Fine-tuning TabPFN-3, TabPFN-3.5 and its fast variant is also cheap, with every run finishing within 1.1 hours, similar to TabICLv2 (1.3 hours), while the longest runs of the other models took 2.7 to 6.9 hours (Appendix~\ref{app:compute}).

\paragraph{Fine-tuning brings permissive models closer to TabPFN-3.5.}
TabPFNv2, TabICLv2, Mitra and Mitra-v2 have permissive weights, while the licenses of the TabPFN models from TabPFN-2.5 onwards prohibit commercial use, including of fine-tuned versions. We compare against TabPFN-3.5 and TabPFN-3.5-Fast without fine-tuning, the strongest non-commercial models. The strongest permissive model, TabICLv2, narrows the gap through fine-tuning (mean normalized score 0.950 to 0.958, against 0.983 and 0.982). On regression, fine-tuned TabICLv2 comes within 0.006 of TabPFN-3.5 and exceeds TabPFN-3.5-Fast (0.978 against 0.984 and 0.970) and on binary tasks, all three lie within 0.007 of each other. On multiclass tasks, however, the gap remains large (0.842 against 0.941 and 0.954) and fine-tuned TabPFNv2 is the strongest permissive model (0.867). Mitra, despite gaining the most from fine-tuning, and Mitra-v2 stay below both TabPFN-3.5 models on every task type.

\section{Discussion and Conclusion}
Across eight models and 55 datasets, fine-tuning improves on ICL on most datasets for every model, but its benefit varies by dataset and shrinks as models become more capable. Where licensing is not a constraint, the fine-tuned TabPFN-3.5 models are the strongest option. For use-cases limited to permissively licensed weights, fine-tuning brings TabICLv2 and TabPFNv2 closer to TabPFN-3.5, but neither matches it. Among the permissive models, TabICLv2 is the strongest choice for binary tasks and for regression tasks once fine-tuned, while fine-tuned TabPFNv2 performs best on multiclass tasks.
On binary tasks, the newest models are already near the best result without fine-tuning, whereas on multiclass and regression tasks even TabPFN-3.5 still gains. As TFMs are pretrained mainly on synthetic data, this points to a possibly larger synthetic-to-real gap for multiclass and regression tasks and thus to opportunities for further prior and model development on these tasks.
In our tests, fine-tuning neither makes TabPFN-3.5, TabICLv2 and Mitra more robust to controlled changes in the training data (Appendix~\ref{app:robustness}) nor compensates for missing target-group data in the ICL context when transferring across data groups (Appendix~\ref{app:grouped}). Beyond these tests, our results are limited to public IID benchmark tasks \citep{puruckerIIDHowGeneral2026}, full fine-tuning with default settings rather than parameter-efficient variants \citep{feuerTuneTablesContextOptimization2024,nguyenTFMRetoucheLightweightInputSpace2026}, and models with official fine-tuning support. Within this scope, fine-tuning is a useful complement to ICL, but its benefit remains difficult to predict and should be checked on validation data for each model and dataset.

\clearpage
\bibliography{refs}
\bibliographystyle{iclr2027_conference}

\clearpage
\appendix
\section{Additional Results}
\subsection{Supplementary Analyses}
\label{app:late}
\paragraph{Late-stage degradation.} Table~\ref{tab:late} compares the validation-selected checkpoint with the last checkpoint after 100 epochs. At epoch 100, every model scores lower than with the selected checkpoint, by 0.006 to 0.038 in mean normalized score. All TabPFN models and TabICLv2 then fall to or below their score without fine-tuning, most clearly TabPFN-2.5 ($-0.026$), as performance can degrade strongly late in training on individual datasets. Validation-based checkpoint selection avoids these losses.

\begin{table}[!ht]
\caption{\textbf{Validation-selected against epoch-100 checkpoints.} Mean normalized scores without fine-tuning (ICL), with the selected checkpoint and with the epoch-100 checkpoint, and the differences of the epoch-100 score to the other two. Bold marks the best of the three scores.}
\label{tab:late}
\centering
\footnotesize
\setlength{\tabcolsep}{9pt}
\begin{tabular}{lccc|cc}
\toprule
 & \multicolumn{5}{c}{Normalized score} \\
\cmidrule(lr){2-6}
Model & ICL & Selected & Epoch 100 & $\Delta$ Ep.\,100\,$-$\,ICL & $\Delta$ Ep.\,100\,$-$\,Sel. \\
\midrule
TabPFNv2 & 0.921 & \textbf{0.948} & 0.910 & $-0.011$ & $-0.038$ \\
TabPFN-2.5 & 0.939 & \textbf{0.952} & 0.913 & $-0.026$ & $-0.038$ \\
TabPFN-3 & 0.960 & \textbf{0.964} & 0.958 & $-0.002$ & $-0.007$ \\
TabPFN-3.5 & 0.983 & \textbf{0.989} & 0.983 & $0.000$ & $-0.006$ \\
TabPFN-3.5-Fast & 0.982 & \textbf{0.990} & 0.981 & $-0.001$ & $-0.010$ \\
TabICLv2 & 0.950 & \textbf{0.958} & 0.946 & $-0.005$ & $-0.013$ \\
Mitra & 0.856 & \textbf{0.919} & 0.901 & $+0.045$ & $-0.019$ \\
Mitra-v2 & 0.934 & \textbf{0.949} & 0.940 & $+0.006$ & $-0.008$ \\
\bottomrule
\end{tabular}
\end{table}

\begin{figure}[!ht]
\centering
\includegraphics[width=\linewidth]{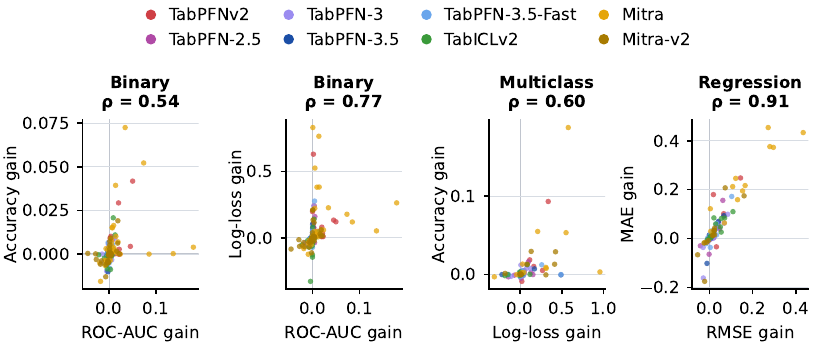}
\caption{\textbf{Agreement on SFT gains across metrics.} Each point is a model--dataset pair, comparing test-metric gains over the same model without fine-tuning. $\rho$ is the Spearman correlation across the plotted pairs. Regression metrics agree more strongly than classification metrics.}
\label{fig:metrics}
\end{figure}

\paragraph{Other metrics.} Figure~\ref{fig:metrics} compares the SFT gains on each task type's primary metric with the gains on a secondary metric. Regression metrics agree most strongly, with a Spearman correlation of $\rho=0.91$ between RMSE and MAE gains, whereas classification results are more metric-specific, with $\rho=0.54$--$0.77$. This makes sense, as the regression metrics are mostly different ways of measuring the same quantity, while classification metrics measure different aspects of performance. Log-loss improvement is relatively large compared to the other metrics, indicating that probability assignments may still improve through SFT when rank (ROC-AUC) and accuracy are already near their ceiling.

\begin{figure}[!ht]
\centering
\includegraphics[width=\linewidth]{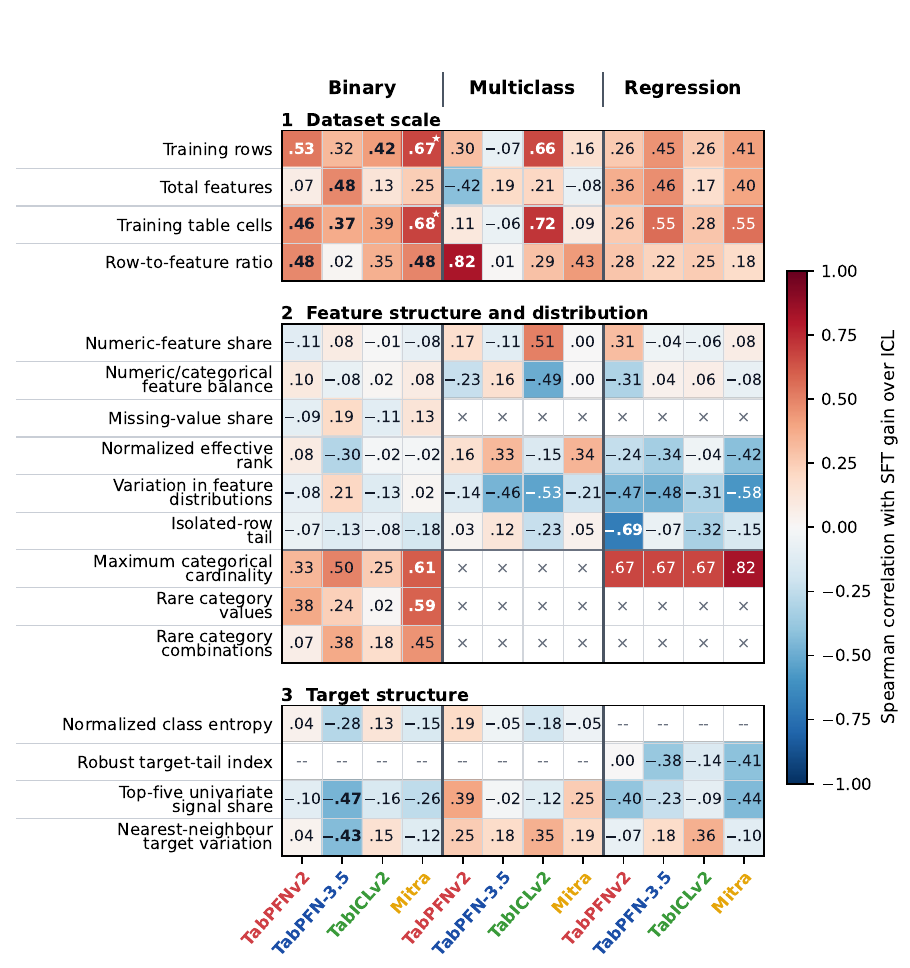}
\caption{\textbf{Fine-tuning gains and dataset characteristics.} Spearman correlation across datasets between a characteristic and the fine-tuning gain $G$ of each model. Bold: bootstrap confidence interval excludes zero. Stars: significant after Benjamini--Hochberg correction ($q<0.05$). $\times$: not estimable, --: not applicable to the task type.}
\label{fig:features}
\end{figure}

\paragraph{Dataset characteristics.} Figure~\ref{fig:features} shows how the fine-tuning gain correlates with dataset characteristics for four representative models. Larger training sets tend to benefit more, but only Mitra on binary tasks ($\rho=0.67$) remains significant after correcting for multiple testing. Other associations differ between models and are not reliable given the number of datasets per task type.

\begin{figure}[!ht]
\centering
\includegraphics[width=\linewidth]{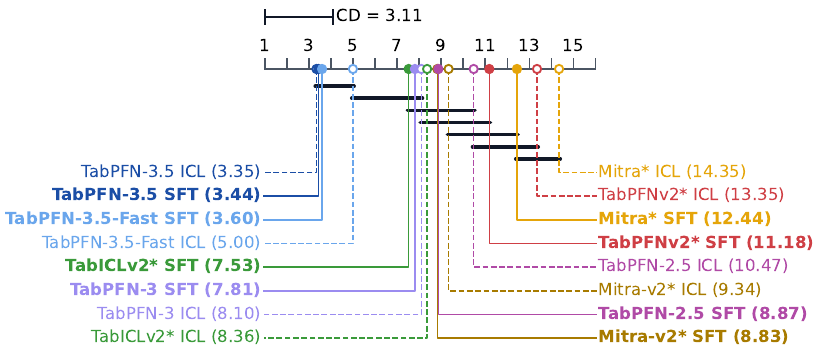}
\caption{\textbf{Critical-difference diagram.} Mean rank over all 55 datasets of every model without (ICL, hollow, dashed) and with fine-tuning (SFT, filled, solid), where rank 1 is the best. Bars connect entries whose mean ranks differ by less than the critical difference (CD) of the Nemenyi test at $\alpha=0.05$ (Friedman $p<0.001$). TabPFN-3.5 and TabPFN-3.5-Fast lead with and without fine-tuning. Fine-tuning improves the mean rank of every model except TabPFN-3.5, but none by more than the CD. *Permissively licensed weights.}
\label{fig:cd}
\end{figure}

\paragraph{Ranks.} Figure~\ref{fig:cd} ranks every model with and without fine-tuning on each dataset and compares the mean ranks with the Friedman and Nemenyi tests \citep{demsarStatisticalComparisonsClassifiers2006}, pooling the three task types.

\FloatBarrier
\subsection{Robustness to Changes in the Training Data}
\label{app:robustness}
We test whether fine-tuning makes TabPFN-3.5, TabICLv2 and Mitra more robust to controlled changes in the training data. Each change is applied with increasing strength to $D_{\mathrm{train}}$, which serves both as fine-tuning data and as ICL context, while the test data stays unchanged unless stated otherwise. If fine-tuning adds robustness, its gain over ICL should grow as the change becomes stronger. Normalized scores use the best result on each dataset across all strengths, so they also show how much each change lowers performance. The paragraphs below describe each change. The full configurations, including the datasets, can be found in the code repository. Runs use three seeds and otherwise follow the main protocol, except that these experiments use early stopping after 16 epochs without validation improvement.

\begin{figure}[!ht]
\centering
\includegraphics[width=0.75\linewidth]{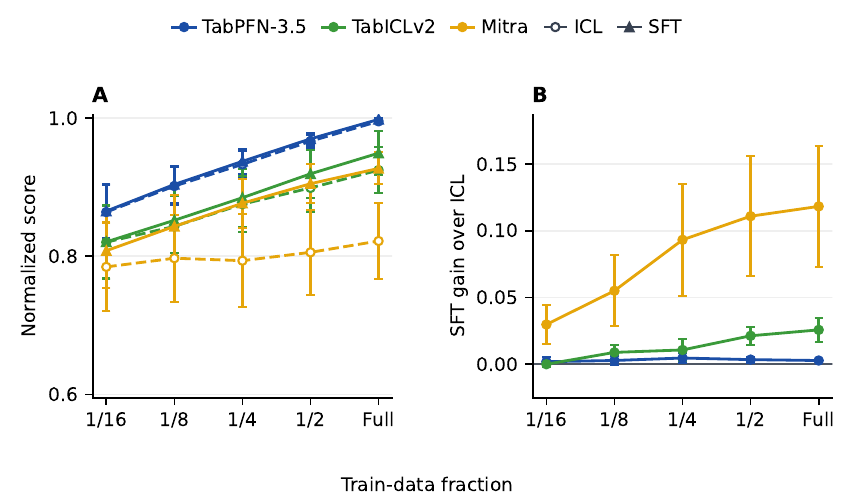}
\caption{\textbf{Training-set size.} (A) Mean normalized score without (ICL) and with fine-tuning (SFT) when only a fraction of the training data is used. (B) Fine-tuning gain in normalized score. Error bars show standard errors across datasets.}
\label{fig:robust-subsample}
\end{figure}

\paragraph{Training-set size.} We draw nested random subsets, stratified by class for classification, of 1/16, 1/8, 1/4, 1/2 and all of $D_{\mathrm{train}}$ on six datasets. With more data (Figure~\ref{fig:robust-subsample}), fine-tuning gains grow with the amount of data for Mitra (from about $+0.03$ to $+0.12$) and less so for TabICLv2, in line with Figure~\ref{fig:features}. TabPFN-3.5 gains almost nothing at any size.

\begin{figure}[!ht]
\centering
\begin{minipage}[t]{0.42\linewidth}
\centering
\includegraphics[width=\linewidth]{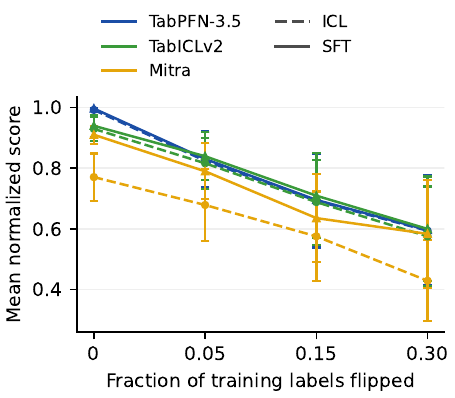}
\end{minipage}\hspace{0.04\linewidth}
\begin{minipage}[t]{0.42\linewidth}
\centering
\includegraphics[width=\linewidth]{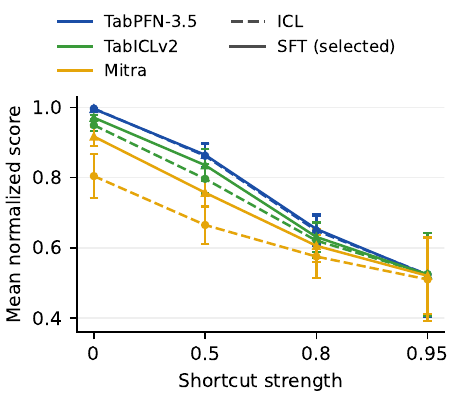}
\end{minipage}
\caption{\textbf{Label noise and spurious features.} Mean normalized score without (dashed) and with (solid) fine-tuning, for increasing label-flip rates (left) and shortcut strengths (right). Error bars show standard errors across datasets.}
\label{fig:robust-noise}
\end{figure}

\paragraph{Label noise and spurious features.} For label noise, we replace 5\%, 15\% or 30\% of the training labels of five classification datasets with a different class drawn uniformly at random, a setting in which ICL with TabPFNv2 has been reported to be robust \citep{huNoiseImmunityContext2026}. For spurious features, we add to five datasets a feature $x=s\,z(y)+\sqrt{1-s^2}\,\varepsilon$ with strength $s\in\{0.5,0.8,0.95\}$, the standardized label or class index $z(y)$ and Gaussian noise $\varepsilon$, while the feature of the test rows is pure noise, similar to the spurious signals studied by \citet{vlontzosEntangledDesignSpurious2026}. Both changes (Figure~\ref{fig:robust-noise}) lower the scores of all models by similar amounts, with or without fine-tuning. Mitra keeps its fine-tuning advantage, but no model becomes more robust.

\begin{figure}[!ht]
\centering
\includegraphics[width=\linewidth]{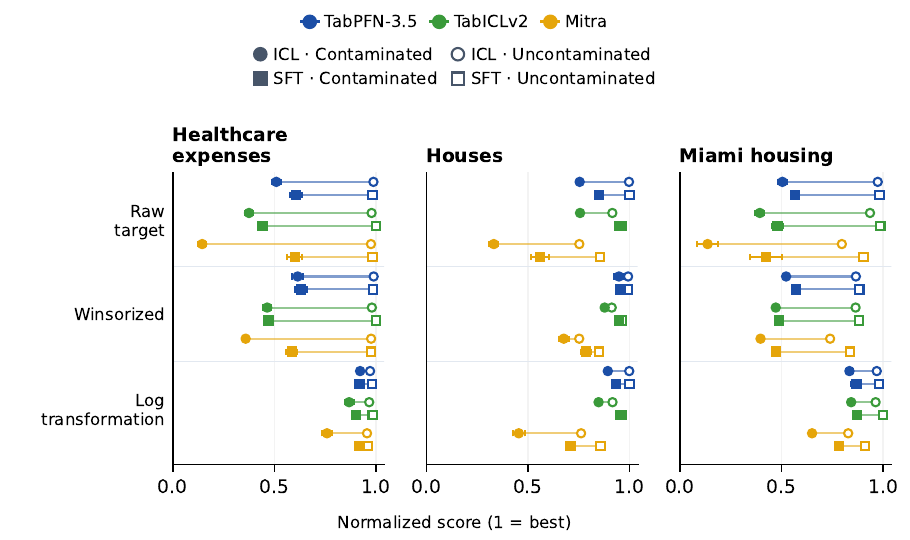}
\caption{\textbf{Heavy-tailed targets.} Normalized score without (circles) and with (squares) fine-tuning, with contaminated (filled) and clean (open) training targets, for three target treatments. Error bars show standard errors across seeds.}
\label{fig:robust-heavy-tail}
\end{figure}

\paragraph{Heavy-tailed targets.} Following analyses of regression under heavy-tailed label contamination \citep{adomaityteHighDimensionalRobustRegression2024}, we turn 1--5\% of the training targets of three regression datasets into extreme outliers. Each selected target is increased by at least ten times the interquartile range of the training targets, plus a random, heavy-tailed (Pareto-distributed) amount. Models are trained on the raw targets, on targets winsorized at their 1st and 99th percentiles \citep{dixonApproximateBehaviorWinsorized1968}, or on log-transformed targets \citep{boxAnalysisTransformations1964}, with predictions mapped back to the original scale. These runs use 50 epochs without early stopping. The outliers strongly lower all scores (Figure~\ref{fig:robust-heavy-tail}). Fine-tuning recovers part of the loss, most for Mitra, whereas log-transforming the target removes most of it with or without fine-tuning.

\FloatBarrier
\subsection{Transfer Across Data Groups}
\label{app:grouped}
\begin{figure}[!ht]
\centering
\includegraphics[width=0.85\linewidth]{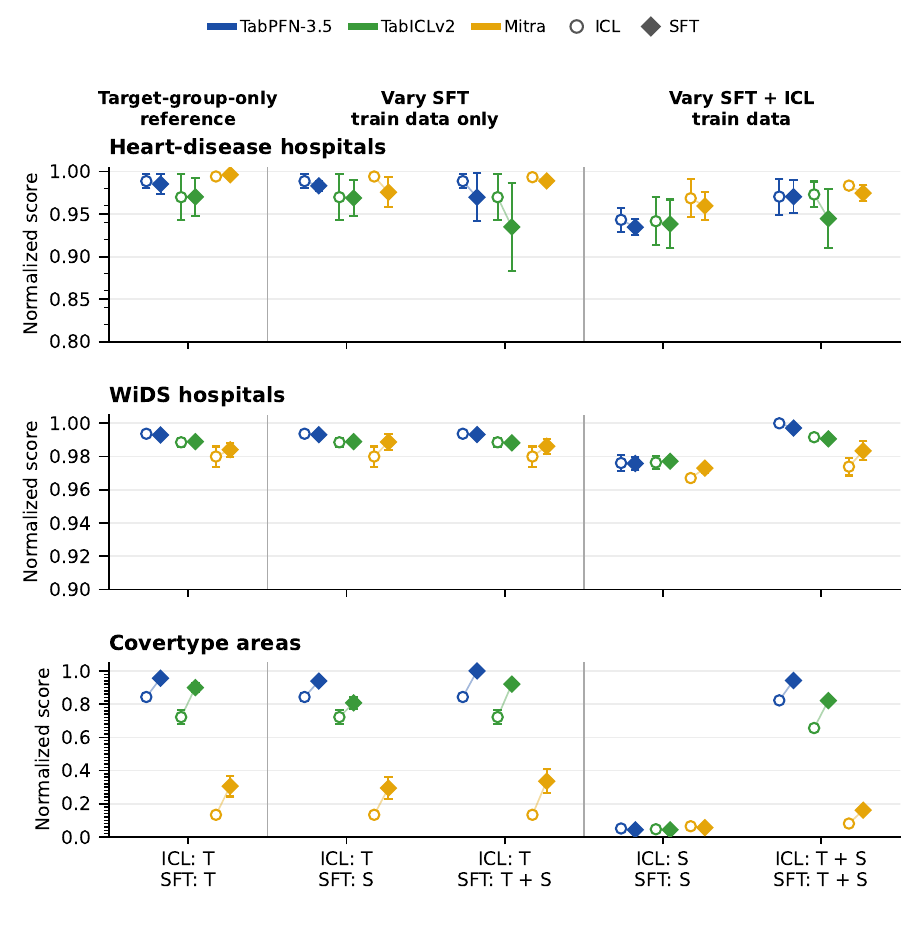}
\caption{\textbf{Transfer across data groups.} Mean normalized score on the target group's test set for each dataset, by which groups provide the ICL context and the fine-tuning data (T: target group, S: the two other groups). Open circles show ICL, filled diamonds SFT. Error bars show standard errors across the three target groups.}
\label{fig:grouped}
\end{figure}

Following \citet{puruckerIIDHowGeneral2026}, we split three datasets into three natural groups each: heart-disease patients from Cleveland, Hungary and VA Long Beach, WiDS diabetes patients from three hospitals, and \texttt{covertype} from the Rawah, Neota and Comanche Peak wilderness areas. Each group has one train--test split, and runs use three seeds. Fine-tuning uses up to 50,000 rows per group and 100 epochs at a constant learning rate without early stopping. For each target group, the ICL context and the fine-tuning data come from the target group (T), the other two groups (S) or both (T\,+\,S), and normalized scores use the best result across these combinations (Figure~\ref{fig:grouped}).

On the heart-disease and WiDS data, fine-tuning changes the mean ROC-AUC by at most 0.03 and mostly lowers it on the heart-disease data. On \texttt{covertype}, where the groups differ strongly, every model scores near zero without target-group context, and fine-tuning does not help. With target-group context, fine-tuning helps all models, and TabPFN-3.5 and TabICLv2 gain most when it uses both T and S (from 0.84 to 1.00 and from 0.72 to 0.92). Fine-tuning can therefore use related groups, but it cannot replace target-group data in the context.

\section{Per-Dataset Scores and Gains}
\label{app:datasets}
\begin{figure}[p]
\centering
\includegraphics[width=\linewidth,height=0.88\textheight,keepaspectratio]{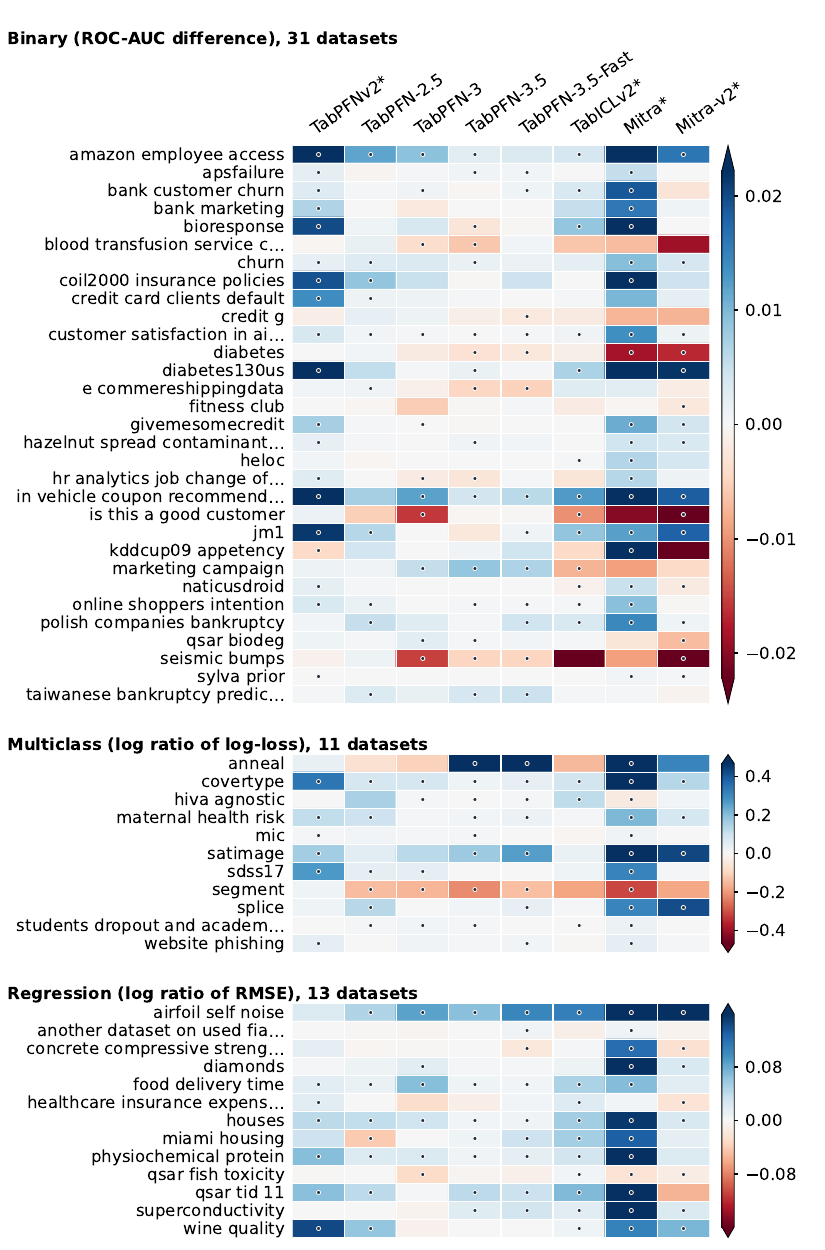}
\caption{\textbf{Fine-tuning gain $G$} per dataset and model, as ROC-AUC difference (binary) or log ratio of ICL to SFT log-loss or RMSE (multiclass, regression). Blue marks datasets where SFT is better and red where ICL is better. Each panel has its own color scale, capped at the 95th percentile of $|G|$, and dots mark gains more than two standard errors from zero. *Permissively licensed weights.}
\label{fig:gains}
\end{figure}

Tables~\ref{tab:datasets-binary}--\ref{tab:datasets-regression} list the raw test metric of every model without (ICL, upper) and with fine-tuning (SFT, lower), as mean $\pm$ standard error over the runs of a dataset (3 splits $\times$ 3 seeds below 2,500 rows, otherwise 1 split $\times$ 3 seeds). The standard errors include the variation between test splits, which affects ICL and SFT alike. Bold marks the best result on each dataset. Figure~\ref{fig:gains} shows the mean fine-tuning gain $G$. Because $G$ is averaged over runs, it can differ from the gain implied by the averaged metrics.

\begin{table}[!ht]
\caption{\textbf{Binary classification:} ROC-AUC (higher is better), ICL (upper) and SFT (lower).}
\label{tab:datasets-binary}
\centering
\scriptsize
\setlength{\tabcolsep}{2pt}
\begin{tabular}{>{\raggedright\arraybackslash}p{1.9cm}@{\hspace{3pt}}lcccccccc}
\toprule
 & & \multicolumn{5}{c}{TabPFN} & TabICLv2 & Mitra & Mitra-v2 \\
\cmidrule(lr){3-7}
Dataset & & v2 & 2.5 & 3 & 3.5 & 3.5-Fast &  &  &  \\
\midrule
amazon employee access & \begin{tabular}[t]{@{}c@{}}{\tiny ICL}\\{\tiny SFT}\end{tabular} & \begin{tabular}[t]{@{}c@{}}.7906{\tiny$\pm$.0105}\\.8356{\tiny$\pm$.0004}\end{tabular} & \begin{tabular}[t]{@{}c@{}}.8222{\tiny$\pm$.0024}\\.8340{\tiny$\pm$.0001}\end{tabular} & \begin{tabular}[t]{@{}c@{}}.8405{\tiny$\pm$.0017}\\.8497{\tiny$\pm$.0010}\end{tabular} & \begin{tabular}[t]{@{}c@{}}.8742{\tiny$\pm$.0009}\\.8768{\tiny$\pm$.0014}\end{tabular} & \begin{tabular}[t]{@{}c@{}}.8743{\tiny$\pm$.0004}\\\textbf{.8775}{\tiny$\pm$.0016}\end{tabular} & \begin{tabular}[t]{@{}c@{}}.8459{\tiny$\pm$.0014}\\.8497{\tiny$\pm$.0011}\end{tabular} & \begin{tabular}[t]{@{}c@{}}.6400{\tiny$\pm$.1786}\\.8190{\tiny$\pm$.0053}\end{tabular} & \begin{tabular}[t]{@{}c@{}}.8272{\tiny$\pm$.0059}\\.8432{\tiny$\pm$.0029}\end{tabular} \\
\specialrule{0.2pt}{0pt}{0pt}
apsfailure & \begin{tabular}[t]{@{}c@{}}{\tiny ICL}\\{\tiny SFT}\end{tabular} & \begin{tabular}[t]{@{}c@{}}.9908{\tiny$\pm$.0003}\\.9927{\tiny$\pm$.0006}\end{tabular} & \begin{tabular}[t]{@{}c@{}}.9949{\tiny$\pm$.0002}\\.9943{\tiny$\pm$.0005}\end{tabular} & \begin{tabular}[t]{@{}c@{}}.9940{\tiny$\pm$.0001}\\.9944{\tiny$\pm$.0003}\end{tabular} & \begin{tabular}[t]{@{}c@{}}.9951{\tiny$\pm$.0000}\\\textbf{.9959}{\tiny$\pm$.0001}\end{tabular} & \begin{tabular}[t]{@{}c@{}}.9947{\tiny$\pm$.0002}\\.9953{\tiny$\pm$.0001}\end{tabular} & \begin{tabular}[t]{@{}c@{}}.9953{\tiny$\pm$.0001}\\.9954{\tiny$\pm$.0003}\end{tabular} & \begin{tabular}[t]{@{}c@{}}.9875{\tiny$\pm$.0007}\\.9927{\tiny$\pm$.0001}\end{tabular} & \begin{tabular}[t]{@{}c@{}}.9929{\tiny$\pm$.0012}\\.9928{\tiny$\pm$.0004}\end{tabular} \\
\specialrule{0.2pt}{0pt}{0pt}
bank customer churn & \begin{tabular}[t]{@{}c@{}}{\tiny ICL}\\{\tiny SFT}\end{tabular} & \begin{tabular}[t]{@{}c@{}}.8760{\tiny$\pm$.0007}\\.8789{\tiny$\pm$.0002}\end{tabular} & \begin{tabular}[t]{@{}c@{}}.8791{\tiny$\pm$.0004}\\.8795{\tiny$\pm$.0001}\end{tabular} & \begin{tabular}[t]{@{}c@{}}.8809{\tiny$\pm$.0003}\\.8817{\tiny$\pm$.0002}\end{tabular} & \begin{tabular}[t]{@{}c@{}}.8822{\tiny$\pm$.0000}\\.8818{\tiny$\pm$.0002}\end{tabular} & \begin{tabular}[t]{@{}c@{}}.8819{\tiny$\pm$.0001}\\\textbf{.8828}{\tiny$\pm$.0001}\end{tabular} & \begin{tabular}[t]{@{}c@{}}.8758{\tiny$\pm$.0012}\\.8791{\tiny$\pm$.0005}\end{tabular} & \begin{tabular}[t]{@{}c@{}}.8582{\tiny$\pm$.0002}\\.8769{\tiny$\pm$.0009}\end{tabular} & \begin{tabular}[t]{@{}c@{}}.8812{\tiny$\pm$.0006}\\.8783{\tiny$\pm$.0016}\end{tabular} \\
\specialrule{0.2pt}{0pt}{0pt}
bank marketing & \begin{tabular}[t]{@{}c@{}}{\tiny ICL}\\{\tiny SFT}\end{tabular} & \begin{tabular}[t]{@{}c@{}}.7624{\tiny$\pm$.0013}\\.7690{\tiny$\pm$.0001}\end{tabular} & \begin{tabular}[t]{@{}c@{}}.7720{\tiny$\pm$.0003}\\.7720{\tiny$\pm$.0003}\end{tabular} & \begin{tabular}[t]{@{}c@{}}.7764{\tiny$\pm$.0004}\\.7742{\tiny$\pm$.0008}\end{tabular} & \begin{tabular}[t]{@{}c@{}}.7764{\tiny$\pm$.0002}\\.7764{\tiny$\pm$.0000}\end{tabular} & \begin{tabular}[t]{@{}c@{}}\textbf{.7765}{\tiny$\pm$.0002}\\.7763{\tiny$\pm$.0000}\end{tabular} & \begin{tabular}[t]{@{}c@{}}.7697{\tiny$\pm$.0066}\\.7749{\tiny$\pm$.0008}\end{tabular} & \begin{tabular}[t]{@{}c@{}}.7588{\tiny$\pm$.0049}\\.7747{\tiny$\pm$.0018}\end{tabular} & \begin{tabular}[t]{@{}c@{}}.7691{\tiny$\pm$.0040}\\.7701{\tiny$\pm$.0037}\end{tabular} \\
\specialrule{0.2pt}{0pt}{0pt}
bioresponse & \begin{tabular}[t]{@{}c@{}}{\tiny ICL}\\{\tiny SFT}\end{tabular} & \begin{tabular}[t]{@{}c@{}}.8676{\tiny$\pm$.0006}\\.8874{\tiny$\pm$.0005}\end{tabular} & \begin{tabular}[t]{@{}c@{}}.8810{\tiny$\pm$.0016}\\.8819{\tiny$\pm$.0016}\end{tabular} & \begin{tabular}[t]{@{}c@{}}.8822{\tiny$\pm$.0024}\\.8857{\tiny$\pm$.0009}\end{tabular} & \begin{tabular}[t]{@{}c@{}}\textbf{.8926}{\tiny$\pm$.0013}\\.8899{\tiny$\pm$.0002}\end{tabular} & \begin{tabular}[t]{@{}c@{}}.8917{\tiny$\pm$.0005}\\.8915{\tiny$\pm$.0003}\end{tabular} & \begin{tabular}[t]{@{}c@{}}.8685{\tiny$\pm$.0019}\\.8771{\tiny$\pm$.0017}\end{tabular} & \begin{tabular}[t]{@{}c@{}}.8168{\tiny$\pm$.0104}\\.8507{\tiny$\pm$.0011}\end{tabular} & \begin{tabular}[t]{@{}c@{}}.8533{\tiny$\pm$.0047}\\.8533{\tiny$\pm$.0047}\end{tabular} \\
\specialrule{0.2pt}{0pt}{0pt}
blood transfusion service center & \begin{tabular}[t]{@{}c@{}}{\tiny ICL}\\{\tiny SFT}\end{tabular} & \begin{tabular}[t]{@{}c@{}}.7521{\tiny$\pm$.0121}\\.7518{\tiny$\pm$.0121}\end{tabular} & \begin{tabular}[t]{@{}c@{}}.7541{\tiny$\pm$.0107}\\\textbf{.7558}{\tiny$\pm$.0104}\end{tabular} & \begin{tabular}[t]{@{}c@{}}.7510{\tiny$\pm$.0117}\\.7472{\tiny$\pm$.0110}\end{tabular} & \begin{tabular}[t]{@{}c@{}}.7529{\tiny$\pm$.0123}\\.7468{\tiny$\pm$.0101}\end{tabular} & \begin{tabular}[t]{@{}c@{}}.7468{\tiny$\pm$.0120}\\.7475{\tiny$\pm$.0115}\end{tabular} & \begin{tabular}[t]{@{}c@{}}.7522{\tiny$\pm$.0123}\\.7460{\tiny$\pm$.0098}\end{tabular} & \begin{tabular}[t]{@{}c@{}}.7434{\tiny$\pm$.0127}\\.7366{\tiny$\pm$.0140}\end{tabular} & \begin{tabular}[t]{@{}c@{}}.7514{\tiny$\pm$.0120}\\.7326{\tiny$\pm$.0095}\end{tabular} \\
\specialrule{0.2pt}{0pt}{0pt}
churn & \begin{tabular}[t]{@{}c@{}}{\tiny ICL}\\{\tiny SFT}\end{tabular} & \begin{tabular}[t]{@{}c@{}}.9433{\tiny$\pm$.0011}\\.9451{\tiny$\pm$.0011}\end{tabular} & \begin{tabular}[t]{@{}c@{}}.9405{\tiny$\pm$.0014}\\.9434{\tiny$\pm$.0006}\end{tabular} & \begin{tabular}[t]{@{}c@{}}.9399{\tiny$\pm$.0009}\\.9431{\tiny$\pm$.0015}\end{tabular} & \begin{tabular}[t]{@{}c@{}}.9437{\tiny$\pm$.0005}\\.9452{\tiny$\pm$.0001}\end{tabular} & \begin{tabular}[t]{@{}c@{}}.9452{\tiny$\pm$.0001}\\.9464{\tiny$\pm$.0006}\end{tabular} & \begin{tabular}[t]{@{}c@{}}.9446{\tiny$\pm$.0019}\\.9467{\tiny$\pm$.0008}\end{tabular} & \begin{tabular}[t]{@{}c@{}}.9353{\tiny$\pm$.0007}\\.9447{\tiny$\pm$.0007}\end{tabular} & \begin{tabular}[t]{@{}c@{}}.9467{\tiny$\pm$.0013}\\\textbf{.9504}{\tiny$\pm$.0003}\end{tabular} \\
\specialrule{0.2pt}{0pt}{0pt}
coil2000 insurance policies & \begin{tabular}[t]{@{}c@{}}{\tiny ICL}\\{\tiny SFT}\end{tabular} & \begin{tabular}[t]{@{}c@{}}.7400{\tiny$\pm$.0016}\\.7593{\tiny$\pm$.0001}\end{tabular} & \begin{tabular}[t]{@{}c@{}}.7547{\tiny$\pm$.0011}\\.7635{\tiny$\pm$.0005}\end{tabular} & \begin{tabular}[t]{@{}c@{}}.7554{\tiny$\pm$.0027}\\.7603{\tiny$\pm$.0024}\end{tabular} & \begin{tabular}[t]{@{}c@{}}.7650{\tiny$\pm$.0003}\\.7648{\tiny$\pm$.0002}\end{tabular} & \begin{tabular}[t]{@{}c@{}}.7606{\tiny$\pm$.0005}\\.7651{\tiny$\pm$.0031}\end{tabular} & \begin{tabular}[t]{@{}c@{}}.7661{\tiny$\pm$.0006}\\.7659{\tiny$\pm$.0007}\end{tabular} & \begin{tabular}[t]{@{}c@{}}.7167{\tiny$\pm$.0012}\\.7400{\tiny$\pm$.0079}\end{tabular} & \begin{tabular}[t]{@{}c@{}}.7633{\tiny$\pm$.0009}\\\textbf{.7678}{\tiny$\pm$.0023}\end{tabular} \\
\specialrule{0.2pt}{0pt}{0pt}
credit card clients default & \begin{tabular}[t]{@{}c@{}}{\tiny ICL}\\{\tiny SFT}\end{tabular} & \begin{tabular}[t]{@{}c@{}}.7757{\tiny$\pm$.0005}\\.7895{\tiny$\pm$.0006}\end{tabular} & \begin{tabular}[t]{@{}c@{}}.7918{\tiny$\pm$.0001}\\.7928{\tiny$\pm$.0001}\end{tabular} & \begin{tabular}[t]{@{}c@{}}.7937{\tiny$\pm$.0002}\\.7948{\tiny$\pm$.0008}\end{tabular} & \begin{tabular}[t]{@{}c@{}}.7958{\tiny$\pm$.0002}\\.7960{\tiny$\pm$.0004}\end{tabular} & \begin{tabular}[t]{@{}c@{}}.7962{\tiny$\pm$.0001}\\\textbf{.7963}{\tiny$\pm$.0002}\end{tabular} & \begin{tabular}[t]{@{}c@{}}.7939{\tiny$\pm$.0001}\\.7941{\tiny$\pm$.0005}\end{tabular} & \begin{tabular}[t]{@{}c@{}}.7798{\tiny$\pm$.0054}\\.7899{\tiny$\pm$.0014}\end{tabular} & \begin{tabular}[t]{@{}c@{}}.7909{\tiny$\pm$.0034}\\.7931{\tiny$\pm$.0037}\end{tabular} \\
\specialrule{0.2pt}{0pt}{0pt}
credit g & \begin{tabular}[t]{@{}c@{}}{\tiny ICL}\\{\tiny SFT}\end{tabular} & \begin{tabular}[t]{@{}c@{}}.7616{\tiny$\pm$.0037}\\.7601{\tiny$\pm$.0043}\end{tabular} & \begin{tabular}[t]{@{}c@{}}.7665{\tiny$\pm$.0044}\\.7684{\tiny$\pm$.0043}\end{tabular} & \begin{tabular}[t]{@{}c@{}}.7786{\tiny$\pm$.0063}\\.7797{\tiny$\pm$.0061}\end{tabular} & \begin{tabular}[t]{@{}c@{}}\textbf{.7978}{\tiny$\pm$.0056}\\.7965{\tiny$\pm$.0054}\end{tabular} & \begin{tabular}[t]{@{}c@{}}.7958{\tiny$\pm$.0065}\\.7936{\tiny$\pm$.0067}\end{tabular} & \begin{tabular}[t]{@{}c@{}}.7925{\tiny$\pm$.0054}\\.7905{\tiny$\pm$.0064}\end{tabular} & \begin{tabular}[t]{@{}c@{}}.7803{\tiny$\pm$.0023}\\.7729{\tiny$\pm$.0055}\end{tabular} & \begin{tabular}[t]{@{}c@{}}.7902{\tiny$\pm$.0048}\\.7827{\tiny$\pm$.0079}\end{tabular} \\
\specialrule{0.2pt}{0pt}{0pt}
customer satisfaction in airline & \begin{tabular}[t]{@{}c@{}}{\tiny ICL}\\{\tiny SFT}\end{tabular} & \begin{tabular}[t]{@{}c@{}}.9900{\tiny$\pm$.0003}\\.9936{\tiny$\pm$.0000}\end{tabular} & \begin{tabular}[t]{@{}c@{}}.9940{\tiny$\pm$.0000}\\.9946{\tiny$\pm$.0000}\end{tabular} & \begin{tabular}[t]{@{}c@{}}.9949{\tiny$\pm$.0000}\\.9953{\tiny$\pm$.0001}\end{tabular} & \begin{tabular}[t]{@{}c@{}}.9957{\tiny$\pm$.0000}\\\textbf{.9958}{\tiny$\pm$.0000}\end{tabular} & \begin{tabular}[t]{@{}c@{}}.9954{\tiny$\pm$.0000}\\.9957{\tiny$\pm$.0001}\end{tabular} & \begin{tabular}[t]{@{}c@{}}.9947{\tiny$\pm$.0000}\\.9954{\tiny$\pm$.0000}\end{tabular} & \begin{tabular}[t]{@{}c@{}}.9817{\tiny$\pm$.0006}\\.9953{\tiny$\pm$.0000}\end{tabular} & \begin{tabular}[t]{@{}c@{}}.9943{\tiny$\pm$.0001}\\.9955{\tiny$\pm$.0001}\end{tabular} \\
\specialrule{0.2pt}{0pt}{0pt}
diabetes & \begin{tabular}[t]{@{}c@{}}{\tiny ICL}\\{\tiny SFT}\end{tabular} & \begin{tabular}[t]{@{}c@{}}.8465{\tiny$\pm$.0014}\\.8465{\tiny$\pm$.0016}\end{tabular} & \begin{tabular}[t]{@{}c@{}}.8461{\tiny$\pm$.0012}\\.8467{\tiny$\pm$.0009}\end{tabular} & \begin{tabular}[t]{@{}c@{}}.8432{\tiny$\pm$.0014}\\.8412{\tiny$\pm$.0023}\end{tabular} & \begin{tabular}[t]{@{}c@{}}\textbf{.8510}{\tiny$\pm$.0019}\\.8477{\tiny$\pm$.0024}\end{tabular} & \begin{tabular}[t]{@{}c@{}}.8507{\tiny$\pm$.0013}\\.8483{\tiny$\pm$.0015}\end{tabular} & \begin{tabular}[t]{@{}c@{}}.8424{\tiny$\pm$.0023}\\.8411{\tiny$\pm$.0023}\end{tabular} & \begin{tabular}[t]{@{}c@{}}.8418{\tiny$\pm$.0025}\\.8234{\tiny$\pm$.0027}\end{tabular} & \begin{tabular}[t]{@{}c@{}}.8442{\tiny$\pm$.0028}\\.8274{\tiny$\pm$.0056}\end{tabular} \\
\specialrule{0.2pt}{0pt}{0pt}
diabetes130us & \begin{tabular}[t]{@{}c@{}}{\tiny ICL}\\{\tiny SFT}\end{tabular} & \begin{tabular}[t]{@{}c@{}}.6381{\tiny$\pm$.0084}\\.6607{\tiny$\pm$.0014}\end{tabular} & \begin{tabular}[t]{@{}c@{}}.6588{\tiny$\pm$.0029}\\.6643{\tiny$\pm$.0013}\end{tabular} & \begin{tabular}[t]{@{}c@{}}.6800{\tiny$\pm$.0005}\\.6802{\tiny$\pm$.0003}\end{tabular} & \begin{tabular}[t]{@{}c@{}}.6944{\tiny$\pm$.0008}\\\textbf{.6959}{\tiny$\pm$.0003}\end{tabular} & \begin{tabular}[t]{@{}c@{}}.6908{\tiny$\pm$.0006}\\.6912{\tiny$\pm$.0007}\end{tabular} & \begin{tabular}[t]{@{}c@{}}.6702{\tiny$\pm$.0035}\\.6773{\tiny$\pm$.0029}\end{tabular} & \begin{tabular}[t]{@{}c@{}}.5242{\tiny$\pm$.0875}\\.6603{\tiny$\pm$.0018}\end{tabular} & \begin{tabular}[t]{@{}c@{}}.6579{\tiny$\pm$.0088}\\.6797{\tiny$\pm$.0027}\end{tabular} \\
\specialrule{0.2pt}{0pt}{0pt}
e commereshippingdata & \begin{tabular}[t]{@{}c@{}}{\tiny ICL}\\{\tiny SFT}\end{tabular} & \begin{tabular}[t]{@{}c@{}}.7411{\tiny$\pm$.0008}\\.7417{\tiny$\pm$.0004}\end{tabular} & \begin{tabular}[t]{@{}c@{}}.7421{\tiny$\pm$.0004}\\.7428{\tiny$\pm$.0003}\end{tabular} & \begin{tabular}[t]{@{}c@{}}.7424{\tiny$\pm$.0002}\\.7413{\tiny$\pm$.0007}\end{tabular} & \begin{tabular}[t]{@{}c@{}}.7428{\tiny$\pm$.0008}\\.7381{\tiny$\pm$.0009}\end{tabular} & \begin{tabular}[t]{@{}c@{}}.7433{\tiny$\pm$.0004}\\.7381{\tiny$\pm$.0003}\end{tabular} & \begin{tabular}[t]{@{}c@{}}.7418{\tiny$\pm$.0015}\\\textbf{.7445}{\tiny$\pm$.0033}\end{tabular} & \begin{tabular}[t]{@{}c@{}}.7399{\tiny$\pm$.0012}\\.7425{\tiny$\pm$.0006}\end{tabular} & \begin{tabular}[t]{@{}c@{}}.7412{\tiny$\pm$.0013}\\.7396{\tiny$\pm$.0025}\end{tabular} \\
\specialrule{0.2pt}{0pt}{0pt}
fitness club & \begin{tabular}[t]{@{}c@{}}{\tiny ICL}\\{\tiny SFT}\end{tabular} & \begin{tabular}[t]{@{}c@{}}.8221{\tiny$\pm$.0036}\\.8221{\tiny$\pm$.0036}\end{tabular} & \begin{tabular}[t]{@{}c@{}}\textbf{.8226}{\tiny$\pm$.0032}\\.8222{\tiny$\pm$.0034}\end{tabular} & \begin{tabular}[t]{@{}c@{}}.8224{\tiny$\pm$.0035}\\.8170{\tiny$\pm$.0054}\end{tabular} & \begin{tabular}[t]{@{}c@{}}.8216{\tiny$\pm$.0035}\\.8213{\tiny$\pm$.0038}\end{tabular} & \begin{tabular}[t]{@{}c@{}}.8219{\tiny$\pm$.0034}\\.8222{\tiny$\pm$.0035}\end{tabular} & \begin{tabular}[t]{@{}c@{}}.8215{\tiny$\pm$.0036}\\.8197{\tiny$\pm$.0041}\end{tabular} & \begin{tabular}[t]{@{}c@{}}.8219{\tiny$\pm$.0033}\\.8215{\tiny$\pm$.0035}\end{tabular} & \begin{tabular}[t]{@{}c@{}}.8221{\tiny$\pm$.0037}\\.8198{\tiny$\pm$.0039}\end{tabular} \\
\specialrule{0.2pt}{0pt}{0pt}
givemesomecredit & \begin{tabular}[t]{@{}c@{}}{\tiny ICL}\\{\tiny SFT}\end{tabular} & \begin{tabular}[t]{@{}c@{}}.8580{\tiny$\pm$.0011}\\.8653{\tiny$\pm$.0003}\end{tabular} & \begin{tabular}[t]{@{}c@{}}.8673{\tiny$\pm$.0001}\\.8675{\tiny$\pm$.0004}\end{tabular} & \begin{tabular}[t]{@{}c@{}}.8705{\tiny$\pm$.0001}\\.8706{\tiny$\pm$.0002}\end{tabular} & \begin{tabular}[t]{@{}c@{}}\textbf{.8722}{\tiny$\pm$.0003}\\.8720{\tiny$\pm$.0002}\end{tabular} & \begin{tabular}[t]{@{}c@{}}.8715{\tiny$\pm$.0003}\\.8716{\tiny$\pm$.0002}\end{tabular} & \begin{tabular}[t]{@{}c@{}}.8694{\tiny$\pm$.0001}\\.8694{\tiny$\pm$.0002}\end{tabular} & \begin{tabular}[t]{@{}c@{}}.8595{\tiny$\pm$.0017}\\.8705{\tiny$\pm$.0018}\end{tabular} & \begin{tabular}[t]{@{}c@{}}.8679{\tiny$\pm$.0015}\\.8720{\tiny$\pm$.0006}\end{tabular} \\
\specialrule{0.2pt}{0pt}{0pt}
hazelnut spread contaminant detection & \begin{tabular}[t]{@{}c@{}}{\tiny ICL}\\{\tiny SFT}\end{tabular} & \begin{tabular}[t]{@{}c@{}}.9852{\tiny$\pm$.0012}\\.9870{\tiny$\pm$.0010}\end{tabular} & \begin{tabular}[t]{@{}c@{}}.9900{\tiny$\pm$.0012}\\.9904{\tiny$\pm$.0012}\end{tabular} & \begin{tabular}[t]{@{}c@{}}.9935{\tiny$\pm$.0009}\\.9934{\tiny$\pm$.0009}\end{tabular} & \begin{tabular}[t]{@{}c@{}}.9954{\tiny$\pm$.0008}\\\textbf{.9961}{\tiny$\pm$.0007}\end{tabular} & \begin{tabular}[t]{@{}c@{}}.9939{\tiny$\pm$.0010}\\.9946{\tiny$\pm$.0009}\end{tabular} & \begin{tabular}[t]{@{}c@{}}.9938{\tiny$\pm$.0008}\\.9937{\tiny$\pm$.0008}\end{tabular} & \begin{tabular}[t]{@{}c@{}}.9817{\tiny$\pm$.0010}\\.9861{\tiny$\pm$.0008}\end{tabular} & \begin{tabular}[t]{@{}c@{}}.9913{\tiny$\pm$.0010}\\.9947{\tiny$\pm$.0007}\end{tabular} \\
\specialrule{0.2pt}{0pt}{0pt}
heloc & \begin{tabular}[t]{@{}c@{}}{\tiny ICL}\\{\tiny SFT}\end{tabular} & \begin{tabular}[t]{@{}c@{}}.7998{\tiny$\pm$.0004}\\.8003{\tiny$\pm$.0002}\end{tabular} & \begin{tabular}[t]{@{}c@{}}.8014{\tiny$\pm$.0003}\\.8010{\tiny$\pm$.0000}\end{tabular} & \begin{tabular}[t]{@{}c@{}}.8005{\tiny$\pm$.0002}\\.8006{\tiny$\pm$.0001}\end{tabular} & \begin{tabular}[t]{@{}c@{}}.8020{\tiny$\pm$.0001}\\.8020{\tiny$\pm$.0001}\end{tabular} & \begin{tabular}[t]{@{}c@{}}.8020{\tiny$\pm$.0005}\\\textbf{.8021}{\tiny$\pm$.0005}\end{tabular} & \begin{tabular}[t]{@{}c@{}}.7998{\tiny$\pm$.0005}\\.8002{\tiny$\pm$.0004}\end{tabular} & \begin{tabular}[t]{@{}c@{}}.7929{\tiny$\pm$.0006}\\.7995{\tiny$\pm$.0002}\end{tabular} & \begin{tabular}[t]{@{}c@{}}.7971{\tiny$\pm$.0036}\\.8010{\tiny$\pm$.0006}\end{tabular} \\
\specialrule{0.2pt}{0pt}{0pt}
hr analytics job change of data scientists & \begin{tabular}[t]{@{}c@{}}{\tiny ICL}\\{\tiny SFT}\end{tabular} & \begin{tabular}[t]{@{}c@{}}.8092{\tiny$\pm$.0004}\\.8119{\tiny$\pm$.0006}\end{tabular} & \begin{tabular}[t]{@{}c@{}}.8120{\tiny$\pm$.0003}\\.8121{\tiny$\pm$.0002}\end{tabular} & \begin{tabular}[t]{@{}c@{}}.8138{\tiny$\pm$.0002}\\.8121{\tiny$\pm$.0003}\end{tabular} & \begin{tabular}[t]{@{}c@{}}\textbf{.8156}{\tiny$\pm$.0004}\\.8129{\tiny$\pm$.0001}\end{tabular} & \begin{tabular}[t]{@{}c@{}}.8151{\tiny$\pm$.0007}\\.8153{\tiny$\pm$.0003}\end{tabular} & \begin{tabular}[t]{@{}c@{}}.8149{\tiny$\pm$.0008}\\.8122{\tiny$\pm$.0027}\end{tabular} & \begin{tabular}[t]{@{}c@{}}.8041{\tiny$\pm$.0010}\\.8105{\tiny$\pm$.0011}\end{tabular} & \begin{tabular}[t]{@{}c@{}}.8111{\tiny$\pm$.0007}\\.8123{\tiny$\pm$.0032}\end{tabular} \\
\specialrule{0.2pt}{0pt}{0pt}
in vehicle coupon recommendation & \begin{tabular}[t]{@{}c@{}}{\tiny ICL}\\{\tiny SFT}\end{tabular} & \begin{tabular}[t]{@{}c@{}}.7951{\tiny$\pm$.0009}\\.8449{\tiny$\pm$.0004}\end{tabular} & \begin{tabular}[t]{@{}c@{}}.8424{\tiny$\pm$.0011}\\.8497{\tiny$\pm$.0029}\end{tabular} & \begin{tabular}[t]{@{}c@{}}.8478{\tiny$\pm$.0012}\\.8597{\tiny$\pm$.0017}\end{tabular} & \begin{tabular}[t]{@{}c@{}}.8645{\tiny$\pm$.0010}\\\textbf{.8686}{\tiny$\pm$.0002}\end{tabular} & \begin{tabular}[t]{@{}c@{}}.8579{\tiny$\pm$.0011}\\.8639{\tiny$\pm$.0002}\end{tabular} & \begin{tabular}[t]{@{}c@{}}.8481{\tiny$\pm$.0007}\\.8606{\tiny$\pm$.0011}\end{tabular} & \begin{tabular}[t]{@{}c@{}}.7732{\tiny$\pm$.0006}\\.8465{\tiny$\pm$.0011}\end{tabular} & \begin{tabular}[t]{@{}c@{}}.8433{\tiny$\pm$.0071}\\.8616{\tiny$\pm$.0009}\end{tabular} \\
\specialrule{0.2pt}{0pt}{0pt}
is this a good customer & \begin{tabular}[t]{@{}c@{}}{\tiny ICL}\\{\tiny SFT}\end{tabular} & \begin{tabular}[t]{@{}c@{}}.7328{\tiny$\pm$.0039}\\.7341{\tiny$\pm$.0052}\end{tabular} & \begin{tabular}[t]{@{}c@{}}.7427{\tiny$\pm$.0070}\\.7374{\tiny$\pm$.0049}\end{tabular} & \begin{tabular}[t]{@{}c@{}}.7509{\tiny$\pm$.0059}\\.7353{\tiny$\pm$.0053}\end{tabular} & \begin{tabular}[t]{@{}c@{}}.7506{\tiny$\pm$.0041}\\.7501{\tiny$\pm$.0040}\end{tabular} & \begin{tabular}[t]{@{}c@{}}\textbf{.7536}{\tiny$\pm$.0050}\\.7534{\tiny$\pm$.0042}\end{tabular} & \begin{tabular}[t]{@{}c@{}}.7486{\tiny$\pm$.0047}\\.7384{\tiny$\pm$.0056}\end{tabular} & \begin{tabular}[t]{@{}c@{}}.7523{\tiny$\pm$.0053}\\.7322{\tiny$\pm$.0118}\end{tabular} & \begin{tabular}[t]{@{}c@{}}.7534{\tiny$\pm$.0055}\\.7258{\tiny$\pm$.0111}\end{tabular} \\
\specialrule{0.2pt}{0pt}{0pt}
jm1 & \begin{tabular}[t]{@{}c@{}}{\tiny ICL}\\{\tiny SFT}\end{tabular} & \begin{tabular}[t]{@{}c@{}}.7498{\tiny$\pm$.0012}\\.7711{\tiny$\pm$.0008}\end{tabular} & \begin{tabular}[t]{@{}c@{}}.7609{\tiny$\pm$.0014}\\.7673{\tiny$\pm$.0017}\end{tabular} & \begin{tabular}[t]{@{}c@{}}.7835{\tiny$\pm$.0000}\\.7836{\tiny$\pm$.0007}\end{tabular} & \begin{tabular}[t]{@{}c@{}}\textbf{.7925}{\tiny$\pm$.0006}\\.7901{\tiny$\pm$.0008}\end{tabular} & \begin{tabular}[t]{@{}c@{}}.7891{\tiny$\pm$.0005}\\.7900{\tiny$\pm$.0005}\end{tabular} & \begin{tabular}[t]{@{}c@{}}.7789{\tiny$\pm$.0023}\\.7877{\tiny$\pm$.0018}\end{tabular} & \begin{tabular}[t]{@{}c@{}}.7380{\tiny$\pm$.0008}\\.7500{\tiny$\pm$.0003}\end{tabular} & \begin{tabular}[t]{@{}c@{}}.7678{\tiny$\pm$.0018}\\.7858{\tiny$\pm$.0020}\end{tabular} \\
\specialrule{0.2pt}{0pt}{0pt}
kddcup09 appetency & \begin{tabular}[t]{@{}c@{}}{\tiny ICL}\\{\tiny SFT}\end{tabular} & \begin{tabular}[t]{@{}c@{}}.8057{\tiny$\pm$.0007}\\.8016{\tiny$\pm$.0022}\end{tabular} & \begin{tabular}[t]{@{}c@{}}.8084{\tiny$\pm$.0061}\\.8127{\tiny$\pm$.0020}\end{tabular} & \begin{tabular}[t]{@{}c@{}}.8175{\tiny$\pm$.0004}\\.8175{\tiny$\pm$.0004}\end{tabular} & \begin{tabular}[t]{@{}c@{}}.8357{\tiny$\pm$.0013}\\\textbf{.8364}{\tiny$\pm$.0006}\end{tabular} & \begin{tabular}[t]{@{}c@{}}.8314{\tiny$\pm$.0024}\\.8359{\tiny$\pm$.0000}\end{tabular} & \begin{tabular}[t]{@{}c@{}}.8107{\tiny$\pm$.0002}\\.8064{\tiny$\pm$.0042}\end{tabular} & \begin{tabular}[t]{@{}c@{}}.7245{\tiny$\pm$.0328}\\.8093{\tiny$\pm$.0059}\end{tabular} & \begin{tabular}[t]{@{}c@{}}.8191{\tiny$\pm$.0030}\\.7902{\tiny$\pm$.0160}\end{tabular} \\
\specialrule{0.2pt}{0pt}{0pt}
marketing campaign & \begin{tabular}[t]{@{}c@{}}{\tiny ICL}\\{\tiny SFT}\end{tabular} & \begin{tabular}[t]{@{}c@{}}.9047{\tiny$\pm$.0069}\\.9058{\tiny$\pm$.0066}\end{tabular} & \begin{tabular}[t]{@{}c@{}}.9096{\tiny$\pm$.0072}\\.9104{\tiny$\pm$.0075}\end{tabular} & \begin{tabular}[t]{@{}c@{}}.9138{\tiny$\pm$.0054}\\.9192{\tiny$\pm$.0049}\end{tabular} & \begin{tabular}[t]{@{}c@{}}.9175{\tiny$\pm$.0061}\\\textbf{.9260}{\tiny$\pm$.0053}\end{tabular} & \begin{tabular}[t]{@{}c@{}}.9123{\tiny$\pm$.0065}\\.9191{\tiny$\pm$.0047}\end{tabular} & \begin{tabular}[t]{@{}c@{}}.9170{\tiny$\pm$.0057}\\.9094{\tiny$\pm$.0048}\end{tabular} & \begin{tabular}[t]{@{}c@{}}.9067{\tiny$\pm$.0044}\\.8977{\tiny$\pm$.0031}\end{tabular} & \begin{tabular}[t]{@{}c@{}}.9220{\tiny$\pm$.0042}\\.9177{\tiny$\pm$.0029}\end{tabular} \\
\specialrule{0.2pt}{0pt}{0pt}
naticusdroid & \begin{tabular}[t]{@{}c@{}}{\tiny ICL}\\{\tiny SFT}\end{tabular} & \begin{tabular}[t]{@{}c@{}}.9843{\tiny$\pm$.0001}\\.9863{\tiny$\pm$.0001}\end{tabular} & \begin{tabular}[t]{@{}c@{}}.9865{\tiny$\pm$.0002}\\.9868{\tiny$\pm$.0000}\end{tabular} & \begin{tabular}[t]{@{}c@{}}.9871{\tiny$\pm$.0000}\\.9872{\tiny$\pm$.0001}\end{tabular} & \begin{tabular}[t]{@{}c@{}}.9873{\tiny$\pm$.0002}\\.9873{\tiny$\pm$.0001}\end{tabular} & \begin{tabular}[t]{@{}c@{}}.9872{\tiny$\pm$.0001}\\.9872{\tiny$\pm$.0001}\end{tabular} & \begin{tabular}[t]{@{}c@{}}\textbf{.9874}{\tiny$\pm$.0001}\\.9864{\tiny$\pm$.0005}\end{tabular} & \begin{tabular}[t]{@{}c@{}}.9809{\tiny$\pm$.0001}\\.9857{\tiny$\pm$.0002}\end{tabular} & \begin{tabular}[t]{@{}c@{}}.9868{\tiny$\pm$.0000}\\.9848{\tiny$\pm$.0003}\end{tabular} \\
\specialrule{0.2pt}{0pt}{0pt}
online shoppers intention & \begin{tabular}[t]{@{}c@{}}{\tiny ICL}\\{\tiny SFT}\end{tabular} & \begin{tabular}[t]{@{}c@{}}.9271{\tiny$\pm$.0002}\\.9305{\tiny$\pm$.0006}\end{tabular} & \begin{tabular}[t]{@{}c@{}}.9294{\tiny$\pm$.0005}\\.9309{\tiny$\pm$.0001}\end{tabular} & \begin{tabular}[t]{@{}c@{}}.9336{\tiny$\pm$.0002}\\.9336{\tiny$\pm$.0003}\end{tabular} & \begin{tabular}[t]{@{}c@{}}.9345{\tiny$\pm$.0002}\\\textbf{.9348}{\tiny$\pm$.0002}\end{tabular} & \begin{tabular}[t]{@{}c@{}}.9341{\tiny$\pm$.0002}\\.9343{\tiny$\pm$.0001}\end{tabular} & \begin{tabular}[t]{@{}c@{}}.9328{\tiny$\pm$.0001}\\.9333{\tiny$\pm$.0001}\end{tabular} & \begin{tabular}[t]{@{}c@{}}.9215{\tiny$\pm$.0005}\\.9308{\tiny$\pm$.0007}\end{tabular} & \begin{tabular}[t]{@{}c@{}}.9343{\tiny$\pm$.0002}\\.9340{\tiny$\pm$.0003}\end{tabular} \\
\specialrule{0.2pt}{0pt}{0pt}
polish companies bankruptcy & \begin{tabular}[t]{@{}c@{}}{\tiny ICL}\\{\tiny SFT}\end{tabular} & \begin{tabular}[t]{@{}c@{}}.9716{\tiny$\pm$.0016}\\.9722{\tiny$\pm$.0026}\end{tabular} & \begin{tabular}[t]{@{}c@{}}.9813{\tiny$\pm$.0010}\\.9863{\tiny$\pm$.0005}\end{tabular} & \begin{tabular}[t]{@{}c@{}}.9860{\tiny$\pm$.0014}\\.9887{\tiny$\pm$.0015}\end{tabular} & \begin{tabular}[t]{@{}c@{}}.9934{\tiny$\pm$.0007}\\.9937{\tiny$\pm$.0002}\end{tabular} & \begin{tabular}[t]{@{}c@{}}.9868{\tiny$\pm$.0007}\\.9911{\tiny$\pm$.0002}\end{tabular} & \begin{tabular}[t]{@{}c@{}}.9835{\tiny$\pm$.0011}\\.9868{\tiny$\pm$.0013}\end{tabular} & \begin{tabular}[t]{@{}c@{}}.9615{\tiny$\pm$.0011}\\.9757{\tiny$\pm$.0011}\end{tabular} & \begin{tabular}[t]{@{}c@{}}.9949{\tiny$\pm$.0004}\\\textbf{.9958}{\tiny$\pm$.0005}\end{tabular} \\
\specialrule{0.2pt}{0pt}{0pt}
qsar biodeg & \begin{tabular}[t]{@{}c@{}}{\tiny ICL}\\{\tiny SFT}\end{tabular} & \begin{tabular}[t]{@{}c@{}}.9373{\tiny$\pm$.0035}\\.9382{\tiny$\pm$.0037}\end{tabular} & \begin{tabular}[t]{@{}c@{}}.9386{\tiny$\pm$.0030}\\.9390{\tiny$\pm$.0029}\end{tabular} & \begin{tabular}[t]{@{}c@{}}.9404{\tiny$\pm$.0031}\\.9429{\tiny$\pm$.0030}\end{tabular} & \begin{tabular}[t]{@{}c@{}}.9421{\tiny$\pm$.0029}\\.9426{\tiny$\pm$.0029}\end{tabular} & \begin{tabular}[t]{@{}c@{}}.9416{\tiny$\pm$.0030}\\.9423{\tiny$\pm$.0024}\end{tabular} & \begin{tabular}[t]{@{}c@{}}.9431{\tiny$\pm$.0025}\\\textbf{.9435}{\tiny$\pm$.0025}\end{tabular} & \begin{tabular}[t]{@{}c@{}}.9373{\tiny$\pm$.0020}\\.9347{\tiny$\pm$.0030}\end{tabular} & \begin{tabular}[t]{@{}c@{}}.9402{\tiny$\pm$.0025}\\.9333{\tiny$\pm$.0031}\end{tabular} \\
\specialrule{0.2pt}{0pt}{0pt}
seismic bumps & \begin{tabular}[t]{@{}c@{}}{\tiny ICL}\\{\tiny SFT}\end{tabular} & \begin{tabular}[t]{@{}c@{}}.7881{\tiny$\pm$.0010}\\.7871{\tiny$\pm$.0015}\end{tabular} & \begin{tabular}[t]{@{}c@{}}.7913{\tiny$\pm$.0003}\\.7924{\tiny$\pm$.0010}\end{tabular} & \begin{tabular}[t]{@{}c@{}}.7996{\tiny$\pm$.0023}\\.7844{\tiny$\pm$.0072}\end{tabular} & \begin{tabular}[t]{@{}c@{}}.7912{\tiny$\pm$.0007}\\.7864{\tiny$\pm$.0001}\end{tabular} & \begin{tabular}[t]{@{}c@{}}.7933{\tiny$\pm$.0014}\\.7885{\tiny$\pm$.0000}\end{tabular} & \begin{tabular}[t]{@{}c@{}}\textbf{.8022}{\tiny$\pm$.0007}\\.7798{\tiny$\pm$.0164}\end{tabular} & \begin{tabular}[t]{@{}c@{}}.7971{\tiny$\pm$.0006}\\.7879{\tiny$\pm$.0109}\end{tabular} & \begin{tabular}[t]{@{}c@{}}.7966{\tiny$\pm$.0005}\\.7510{\tiny$\pm$.0152}\end{tabular} \\
\specialrule{0.2pt}{0pt}{0pt}
sylva prior & \begin{tabular}[t]{@{}c@{}}{\tiny ICL}\\{\tiny SFT}\end{tabular} & \begin{tabular}[t]{@{}c@{}}.9994{\tiny$\pm$.0001}\\.9995{\tiny$\pm$.0000}\end{tabular} & \begin{tabular}[t]{@{}c@{}}.9996{\tiny$\pm$.0000}\\.9995{\tiny$\pm$.0000}\end{tabular} & \begin{tabular}[t]{@{}c@{}}.9994{\tiny$\pm$.0000}\\.9995{\tiny$\pm$.0001}\end{tabular} & \begin{tabular}[t]{@{}c@{}}.9997{\tiny$\pm$.0000}\\\textbf{.9998}{\tiny$\pm$.0001}\end{tabular} & \begin{tabular}[t]{@{}c@{}}.9996{\tiny$\pm$.0000}\\.9996{\tiny$\pm$.0001}\end{tabular} & \begin{tabular}[t]{@{}c@{}}.9995{\tiny$\pm$.0001}\\.9995{\tiny$\pm$.0001}\end{tabular} & \begin{tabular}[t]{@{}c@{}}.9991{\tiny$\pm$.0000}\\\textbf{.9998}{\tiny$\pm$.0001}\end{tabular} & \begin{tabular}[t]{@{}c@{}}.9996{\tiny$\pm$.0000}\\.9997{\tiny$\pm$.0000}\end{tabular} \\
\specialrule{0.2pt}{0pt}{0pt}
taiwanese bankruptcy prediction & \begin{tabular}[t]{@{}c@{}}{\tiny ICL}\\{\tiny SFT}\end{tabular} & \begin{tabular}[t]{@{}c@{}}.9400{\tiny$\pm$.0013}\\.9403{\tiny$\pm$.0008}\end{tabular} & \begin{tabular}[t]{@{}c@{}}.9465{\tiny$\pm$.0011}\\.9496{\tiny$\pm$.0004}\end{tabular} & \begin{tabular}[t]{@{}c@{}}.9516{\tiny$\pm$.0019}\\.9533{\tiny$\pm$.0028}\end{tabular} & \begin{tabular}[t]{@{}c@{}}.9559{\tiny$\pm$.0007}\\.9596{\tiny$\pm$.0009}\end{tabular} & \begin{tabular}[t]{@{}c@{}}.9557{\tiny$\pm$.0015}\\\textbf{.9604}{\tiny$\pm$.0007}\end{tabular} & \begin{tabular}[t]{@{}c@{}}.9479{\tiny$\pm$.0007}\\.9484{\tiny$\pm$.0021}\end{tabular} & \begin{tabular}[t]{@{}c@{}}.9449{\tiny$\pm$.0006}\\.9453{\tiny$\pm$.0007}\end{tabular} & \begin{tabular}[t]{@{}c@{}}.9552{\tiny$\pm$.0005}\\.9544{\tiny$\pm$.0017}\end{tabular} \\
\bottomrule
\end{tabular}

\end{table}

\begin{table}[!ht]
\caption{\textbf{Multiclass classification:} log-loss (lower is better), ICL (upper) and SFT (lower).}
\label{tab:datasets-multiclass}
\centering
\scriptsize
\setlength{\tabcolsep}{2pt}
\begin{tabular}{>{\raggedright\arraybackslash}p{1.9cm}@{\hspace{3pt}}lcccccccc}
\toprule
 & & \multicolumn{5}{c}{TabPFN} & TabICLv2 & Mitra & Mitra-v2 \\
\cmidrule(lr){3-7}
Dataset & & v2 & 2.5 & 3 & 3.5 & 3.5-Fast &  &  &  \\
\midrule
anneal & \begin{tabular}[t]{@{}c@{}}{\tiny ICL}\\{\tiny SFT}\end{tabular} & \begin{tabular}[t]{@{}c@{}}.0096{\tiny$\pm$.0027}\\.0082{\tiny$\pm$.0018}\end{tabular} & \begin{tabular}[t]{@{}c@{}}.0097{\tiny$\pm$.0030}\\.0094{\tiny$\pm$.0025}\end{tabular} & \begin{tabular}[t]{@{}c@{}}.0144{\tiny$\pm$.0030}\\.0154{\tiny$\pm$.0027}\end{tabular} & \begin{tabular}[t]{@{}c@{}}.0084{\tiny$\pm$.0029}\\\textbf{.0071}{\tiny$\pm$.0029}\end{tabular} & \begin{tabular}[t]{@{}c@{}}.0077{\tiny$\pm$.0032}\\.0074{\tiny$\pm$.0033}\end{tabular} & \begin{tabular}[t]{@{}c@{}}.0161{\tiny$\pm$.0042}\\.0185{\tiny$\pm$.0041}\end{tabular} & \begin{tabular}[t]{@{}c@{}}.0498{\tiny$\pm$.0034}\\.0305{\tiny$\pm$.0078}\end{tabular} & \begin{tabular}[t]{@{}c@{}}.0167{\tiny$\pm$.0028}\\.0162{\tiny$\pm$.0042}\end{tabular} \\
\specialrule{0.2pt}{0pt}{0pt}
covertype & \begin{tabular}[t]{@{}c@{}}{\tiny ICL}\\{\tiny SFT}\end{tabular} & \begin{tabular}[t]{@{}c@{}}.656{\tiny$\pm$.012}\\.468{\tiny$\pm$.004}\end{tabular} & \begin{tabular}[t]{@{}c@{}}.468{\tiny$\pm$.005}\\.432{\tiny$\pm$.001}\end{tabular} & \begin{tabular}[t]{@{}c@{}}.435{\tiny$\pm$.001}\\.402{\tiny$\pm$.000}\end{tabular} & \begin{tabular}[t]{@{}c@{}}.398{\tiny$\pm$.001}\\\textbf{.390}{\tiny$\pm$.001}\end{tabular} & \begin{tabular}[t]{@{}c@{}}.407{\tiny$\pm$.001}\\.392{\tiny$\pm$.001}\end{tabular} & \begin{tabular}[t]{@{}c@{}}.443{\tiny$\pm$.001}\\.407{\tiny$\pm$.001}\end{tabular} & \begin{tabular}[t]{@{}c@{}}.865{\tiny$\pm$.002}\\.485{\tiny$\pm$.001}\end{tabular} & \begin{tabular}[t]{@{}c@{}}.590{\tiny$\pm$.001}\\.517{\tiny$\pm$.003}\end{tabular} \\
\specialrule{0.2pt}{0pt}{0pt}
hiva agnostic & \begin{tabular}[t]{@{}c@{}}{\tiny ICL}\\{\tiny SFT}\end{tabular} & \begin{tabular}[t]{@{}c@{}}.179{\tiny$\pm$.002}\\.179{\tiny$\pm$.002}\end{tabular} & \begin{tabular}[t]{@{}c@{}}.208{\tiny$\pm$.032}\\.175{\tiny$\pm$.000}\end{tabular} & \begin{tabular}[t]{@{}c@{}}.178{\tiny$\pm$.000}\\.176{\tiny$\pm$.000}\end{tabular} & \begin{tabular}[t]{@{}c@{}}.174{\tiny$\pm$.000}\\.174{\tiny$\pm$.000}\end{tabular} & \begin{tabular}[t]{@{}c@{}}.176{\tiny$\pm$.000}\\.174{\tiny$\pm$.000}\end{tabular} & \begin{tabular}[t]{@{}c@{}}.197{\tiny$\pm$.007}\\.175{\tiny$\pm$.000}\end{tabular} & \begin{tabular}[t]{@{}c@{}}\textbf{.172}{\tiny$\pm$.002}\\.179{\tiny$\pm$.002}\end{tabular} & \begin{tabular}[t]{@{}c@{}}.176{\tiny$\pm$.002}\\.174{\tiny$\pm$.002}\end{tabular} \\
\specialrule{0.2pt}{0pt}{0pt}
maternal health risk & \begin{tabular}[t]{@{}c@{}}{\tiny ICL}\\{\tiny SFT}\end{tabular} & \begin{tabular}[t]{@{}c@{}}.428{\tiny$\pm$.011}\\.382{\tiny$\pm$.010}\end{tabular} & \begin{tabular}[t]{@{}c@{}}.438{\tiny$\pm$.008}\\.397{\tiny$\pm$.006}\end{tabular} & \begin{tabular}[t]{@{}c@{}}.368{\tiny$\pm$.005}\\.366{\tiny$\pm$.011}\end{tabular} & \begin{tabular}[t]{@{}c@{}}.359{\tiny$\pm$.007}\\\textbf{.355}{\tiny$\pm$.008}\end{tabular} & \begin{tabular}[t]{@{}c@{}}.365{\tiny$\pm$.007}\\.356{\tiny$\pm$.009}\end{tabular} & \begin{tabular}[t]{@{}c@{}}.363{\tiny$\pm$.008}\\.361{\tiny$\pm$.009}\end{tabular} & \begin{tabular}[t]{@{}c@{}}.489{\tiny$\pm$.005}\\.397{\tiny$\pm$.009}\end{tabular} & \begin{tabular}[t]{@{}c@{}}.410{\tiny$\pm$.008}\\.379{\tiny$\pm$.014}\end{tabular} \\
\specialrule{0.2pt}{0pt}{0pt}
mic & \begin{tabular}[t]{@{}c@{}}{\tiny ICL}\\{\tiny SFT}\end{tabular} & \begin{tabular}[t]{@{}c@{}}.462{\tiny$\pm$.008}\\.458{\tiny$\pm$.008}\end{tabular} & \begin{tabular}[t]{@{}c@{}}.449{\tiny$\pm$.006}\\.443{\tiny$\pm$.008}\end{tabular} & \begin{tabular}[t]{@{}c@{}}.449{\tiny$\pm$.007}\\.447{\tiny$\pm$.010}\end{tabular} & \begin{tabular}[t]{@{}c@{}}.434{\tiny$\pm$.005}\\\textbf{.432}{\tiny$\pm$.005}\end{tabular} & \begin{tabular}[t]{@{}c@{}}.438{\tiny$\pm$.007}\\.438{\tiny$\pm$.008}\end{tabular} & \begin{tabular}[t]{@{}c@{}}.448{\tiny$\pm$.009}\\.452{\tiny$\pm$.009}\end{tabular} & \begin{tabular}[t]{@{}c@{}}.469{\tiny$\pm$.006}\\.462{\tiny$\pm$.008}\end{tabular} & \begin{tabular}[t]{@{}c@{}}.443{\tiny$\pm$.004}\\.445{\tiny$\pm$.007}\end{tabular} \\
\specialrule{0.2pt}{0pt}{0pt}
satimage & \begin{tabular}[t]{@{}c@{}}{\tiny ICL}\\{\tiny SFT}\end{tabular} & \begin{tabular}[t]{@{}c@{}}.197{\tiny$\pm$.002}\\.167{\tiny$\pm$.002}\end{tabular} & \begin{tabular}[t]{@{}c@{}}.164{\tiny$\pm$.001}\\.157{\tiny$\pm$.004}\end{tabular} & \begin{tabular}[t]{@{}c@{}}.141{\tiny$\pm$.003}\\.125{\tiny$\pm$.006}\end{tabular} & \begin{tabular}[t]{@{}c@{}}.140{\tiny$\pm$.001}\\.118{\tiny$\pm$.004}\end{tabular} & \begin{tabular}[t]{@{}c@{}}.143{\tiny$\pm$.001}\\\textbf{.111}{\tiny$\pm$.001}\end{tabular} & \begin{tabular}[t]{@{}c@{}}.151{\tiny$\pm$.004}\\.147{\tiny$\pm$.003}\end{tabular} & \begin{tabular}[t]{@{}c@{}}.290{\tiny$\pm$.002}\\.167{\tiny$\pm$.002}\end{tabular} & \begin{tabular}[t]{@{}c@{}}.175{\tiny$\pm$.001}\\.115{\tiny$\pm$.003}\end{tabular} \\
\specialrule{0.2pt}{0pt}{0pt}
sdss17 & \begin{tabular}[t]{@{}c@{}}{\tiny ICL}\\{\tiny SFT}\end{tabular} & \begin{tabular}[t]{@{}c@{}}.0898{\tiny$\pm$.0007}\\.0687{\tiny$\pm$.0004}\end{tabular} & \begin{tabular}[t]{@{}c@{}}.0788{\tiny$\pm$.0008}\\.0753{\tiny$\pm$.0002}\end{tabular} & \begin{tabular}[t]{@{}c@{}}.0645{\tiny$\pm$.0004}\\.0616{\tiny$\pm$.0001}\end{tabular} & \begin{tabular}[t]{@{}c@{}}.0567{\tiny$\pm$.0003}\\\textbf{.0566}{\tiny$\pm$.0002}\end{tabular} & \begin{tabular}[t]{@{}c@{}}.0569{\tiny$\pm$.0002}\\.0569{\tiny$\pm$.0002}\end{tabular} & \begin{tabular}[t]{@{}c@{}}.0731{\tiny$\pm$.0003}\\.0716{\tiny$\pm$.0005}\end{tabular} & \begin{tabular}[t]{@{}c@{}}.0898{\tiny$\pm$.0003}\\.0657{\tiny$\pm$.0002}\end{tabular} & \begin{tabular}[t]{@{}c@{}}.0648{\tiny$\pm$.0005}\\.0642{\tiny$\pm$.0009}\end{tabular} \\
\specialrule{0.2pt}{0pt}{0pt}
segment & \begin{tabular}[t]{@{}c@{}}{\tiny ICL}\\{\tiny SFT}\end{tabular} & \begin{tabular}[t]{@{}c@{}}.0523{\tiny$\pm$.0076}\\.0504{\tiny$\pm$.0023}\end{tabular} & \begin{tabular}[t]{@{}c@{}}.0638{\tiny$\pm$.0022}\\.0735{\tiny$\pm$.0010}\end{tabular} & \begin{tabular}[t]{@{}c@{}}.0457{\tiny$\pm$.0011}\\.0537{\tiny$\pm$.0044}\end{tabular} & \begin{tabular}[t]{@{}c@{}}.0502{\tiny$\pm$.0033}\\.0624{\tiny$\pm$.0029}\end{tabular} & \begin{tabular}[t]{@{}c@{}}\textbf{.0400}{\tiny$\pm$.0014}\\.0460{\tiny$\pm$.0021}\end{tabular} & \begin{tabular}[t]{@{}c@{}}.0567{\tiny$\pm$.0031}\\.0687{\tiny$\pm$.0073}\end{tabular} & \begin{tabular}[t]{@{}c@{}}.0722{\tiny$\pm$.0022}\\.0986{\tiny$\pm$.0011}\end{tabular} & \begin{tabular}[t]{@{}c@{}}.0471{\tiny$\pm$.0018}\\.0568{\tiny$\pm$.0044}\end{tabular} \\
\specialrule{0.2pt}{0pt}{0pt}
splice & \begin{tabular}[t]{@{}c@{}}{\tiny ICL}\\{\tiny SFT}\end{tabular} & \begin{tabular}[t]{@{}c@{}}.0890{\tiny$\pm$.0010}\\.0871{\tiny$\pm$.0011}\end{tabular} & \begin{tabular}[t]{@{}c@{}}.0875{\tiny$\pm$.0006}\\.0769{\tiny$\pm$.0005}\end{tabular} & \begin{tabular}[t]{@{}c@{}}.0792{\tiny$\pm$.0011}\\.0791{\tiny$\pm$.0010}\end{tabular} & \begin{tabular}[t]{@{}c@{}}.0735{\tiny$\pm$.0003}\\\textbf{.0725}{\tiny$\pm$.0004}\end{tabular} & \begin{tabular}[t]{@{}c@{}}.0773{\tiny$\pm$.0009}\\.0745{\tiny$\pm$.0005}\end{tabular} & \begin{tabular}[t]{@{}c@{}}.0759{\tiny$\pm$.0006}\\.0755{\tiny$\pm$.0006}\end{tabular} & \begin{tabular}[t]{@{}c@{}}.122{\tiny$\pm$.001}\\.0895{\tiny$\pm$.0020}\end{tabular} & \begin{tabular}[t]{@{}c@{}}.122{\tiny$\pm$.001}\\.0809{\tiny$\pm$.0012}\end{tabular} \\
\specialrule{0.2pt}{0pt}{0pt}
students dropout and academic success & \begin{tabular}[t]{@{}c@{}}{\tiny ICL}\\{\tiny SFT}\end{tabular} & \begin{tabular}[t]{@{}c@{}}.554{\tiny$\pm$.001}\\.554{\tiny$\pm$.001}\end{tabular} & \begin{tabular}[t]{@{}c@{}}.552{\tiny$\pm$.001}\\.546{\tiny$\pm$.000}\end{tabular} & \begin{tabular}[t]{@{}c@{}}.562{\tiny$\pm$.002}\\.556{\tiny$\pm$.001}\end{tabular} & \begin{tabular}[t]{@{}c@{}}.537{\tiny$\pm$.001}\\\textbf{.533}{\tiny$\pm$.000}\end{tabular} & \begin{tabular}[t]{@{}c@{}}.541{\tiny$\pm$.001}\\.540{\tiny$\pm$.002}\end{tabular} & \begin{tabular}[t]{@{}c@{}}.558{\tiny$\pm$.004}\\.557{\tiny$\pm$.004}\end{tabular} & \begin{tabular}[t]{@{}c@{}}.581{\tiny$\pm$.002}\\.565{\tiny$\pm$.000}\end{tabular} & \begin{tabular}[t]{@{}c@{}}.541{\tiny$\pm$.001}\\.543{\tiny$\pm$.002}\end{tabular} \\
\specialrule{0.2pt}{0pt}{0pt}
website phishing & \begin{tabular}[t]{@{}c@{}}{\tiny ICL}\\{\tiny SFT}\end{tabular} & \begin{tabular}[t]{@{}c@{}}.246{\tiny$\pm$.005}\\.236{\tiny$\pm$.006}\end{tabular} & \begin{tabular}[t]{@{}c@{}}.230{\tiny$\pm$.005}\\.230{\tiny$\pm$.004}\end{tabular} & \begin{tabular}[t]{@{}c@{}}.226{\tiny$\pm$.007}\\.223{\tiny$\pm$.008}\end{tabular} & \begin{tabular}[t]{@{}c@{}}.221{\tiny$\pm$.008}\\.221{\tiny$\pm$.008}\end{tabular} & \begin{tabular}[t]{@{}c@{}}.222{\tiny$\pm$.007}\\\textbf{.220}{\tiny$\pm$.008}\end{tabular} & \begin{tabular}[t]{@{}c@{}}.229{\tiny$\pm$.007}\\.231{\tiny$\pm$.007}\end{tabular} & \begin{tabular}[t]{@{}c@{}}.246{\tiny$\pm$.006}\\.236{\tiny$\pm$.007}\end{tabular} & \begin{tabular}[t]{@{}c@{}}.236{\tiny$\pm$.005}\\.236{\tiny$\pm$.011}\end{tabular} \\
\bottomrule
\end{tabular}

\end{table}

\begin{table}[!ht]
\caption{\textbf{Regression:} RMSE (lower is better), ICL (upper) and SFT (lower).}
\label{tab:datasets-regression}
\centering
\scriptsize
\setlength{\tabcolsep}{1pt}
\begin{tabular}{>{\raggedright\arraybackslash}p{1.9cm}@{\hspace{3pt}}lcccccccc}
\toprule
 & & \multicolumn{5}{c}{TabPFN} & TabICLv2 & Mitra & Mitra-v2 \\
\cmidrule(lr){3-7}
Dataset & & v2 & 2.5 & 3 & 3.5 & 3.5-Fast &  &  &  \\
\midrule
airfoil self noise & \begin{tabular}[t]{@{}c@{}}{\tiny ICL}\\{\tiny SFT}\end{tabular} & \begin{tabular}[t]{@{}c@{}}1.094{\tiny$\pm$0.033}\\1.071{\tiny$\pm$0.037}\end{tabular} & \begin{tabular}[t]{@{}c@{}}1.132{\tiny$\pm$0.035}\\1.078{\tiny$\pm$0.029}\end{tabular} & \begin{tabular}[t]{@{}c@{}}1.035{\tiny$\pm$0.026}\\\textbf{0.951}{\tiny$\pm$0.026}\end{tabular} & \begin{tabular}[t]{@{}c@{}}1.031{\tiny$\pm$0.033}\\0.970{\tiny$\pm$0.048}\end{tabular} & \begin{tabular}[t]{@{}c@{}}1.096{\tiny$\pm$0.035}\\0.993{\tiny$\pm$0.046}\end{tabular} & \begin{tabular}[t]{@{}c@{}}1.078{\tiny$\pm$0.022}\\0.967{\tiny$\pm$0.020}\end{tabular} & \begin{tabular}[t]{@{}c@{}}1.655{\tiny$\pm$0.022}\\1.075{\tiny$\pm$0.029}\end{tabular} & \begin{tabular}[t]{@{}c@{}}1.204{\tiny$\pm$0.046}\\1.028{\tiny$\pm$0.046}\end{tabular} \\
\specialrule{0.2pt}{0pt}{0pt}
another dataset on used fiat 500 & \begin{tabular}[t]{@{}c@{}}{\tiny ICL}\\{\tiny SFT}\end{tabular} & \begin{tabular}[t]{@{}c@{}}731{\tiny$\pm$11}\\732{\tiny$\pm$13}\end{tabular} & \begin{tabular}[t]{@{}c@{}}727{\tiny$\pm$10}\\729{\tiny$\pm$11}\end{tabular} & \begin{tabular}[t]{@{}c@{}}712{\tiny$\pm$8}\\715{\tiny$\pm$8}\end{tabular} & \begin{tabular}[t]{@{}c@{}}\textbf{698}{\tiny$\pm$8}\\699{\tiny$\pm$7}\end{tabular} & \begin{tabular}[t]{@{}c@{}}703{\tiny$\pm$8}\\699{\tiny$\pm$8}\end{tabular} & \begin{tabular}[t]{@{}c@{}}714{\tiny$\pm$8}\\721{\tiny$\pm$8}\end{tabular} & \begin{tabular}[t]{@{}c@{}}751{\tiny$\pm$9}\\746{\tiny$\pm$9}\end{tabular} & \begin{tabular}[t]{@{}c@{}}716{\tiny$\pm$7}\\719{\tiny$\pm$8}\end{tabular} \\
\specialrule{0.2pt}{0pt}{0pt}
concrete compressive strength & \begin{tabular}[t]{@{}c@{}}{\tiny ICL}\\{\tiny SFT}\end{tabular} & \begin{tabular}[t]{@{}c@{}}4.088{\tiny$\pm$0.036}\\4.027{\tiny$\pm$0.054}\end{tabular} & \begin{tabular}[t]{@{}c@{}}3.872{\tiny$\pm$0.018}\\3.885{\tiny$\pm$0.017}\end{tabular} & \begin{tabular}[t]{@{}c@{}}3.908{\tiny$\pm$0.024}\\3.915{\tiny$\pm$0.015}\end{tabular} & \begin{tabular}[t]{@{}c@{}}3.694{\tiny$\pm$0.019}\\3.698{\tiny$\pm$0.032}\end{tabular} & \begin{tabular}[t]{@{}c@{}}3.793{\tiny$\pm$0.015}\\3.856{\tiny$\pm$0.016}\end{tabular} & \begin{tabular}[t]{@{}c@{}}3.741{\tiny$\pm$0.019}\\3.731{\tiny$\pm$0.018}\end{tabular} & \begin{tabular}[t]{@{}c@{}}4.741{\tiny$\pm$0.045}\\4.198{\tiny$\pm$0.046}\end{tabular} & \begin{tabular}[t]{@{}c@{}}\textbf{3.649}{\tiny$\pm$0.022}\\3.742{\tiny$\pm$0.037}\end{tabular} \\
\specialrule{0.2pt}{0pt}{0pt}
diamonds & \begin{tabular}[t]{@{}c@{}}{\tiny ICL}\\{\tiny SFT}\end{tabular} & \begin{tabular}[t]{@{}c@{}}525{\tiny$\pm$1}\\524{\tiny$\pm$0}\end{tabular} & \begin{tabular}[t]{@{}c@{}}507{\tiny$\pm$2}\\502{\tiny$\pm$0}\end{tabular} & \begin{tabular}[t]{@{}c@{}}498{\tiny$\pm$1}\\\textbf{489}{\tiny$\pm$2}\end{tabular} & \begin{tabular}[t]{@{}c@{}}493{\tiny$\pm$1}\\491{\tiny$\pm$0}\end{tabular} & \begin{tabular}[t]{@{}c@{}}498{\tiny$\pm$1}\\497{\tiny$\pm$0}\end{tabular} & \begin{tabular}[t]{@{}c@{}}508{\tiny$\pm$1}\\504{\tiny$\pm$3}\end{tabular} & \begin{tabular}[t]{@{}c@{}}634{\tiny$\pm$5}\\537{\tiny$\pm$2}\end{tabular} & \begin{tabular}[t]{@{}c@{}}544{\tiny$\pm$2}\\531{\tiny$\pm$2}\end{tabular} \\
\specialrule{0.2pt}{0pt}{0pt}
food delivery time & \begin{tabular}[t]{@{}c@{}}{\tiny ICL}\\{\tiny SFT}\end{tabular} & \begin{tabular}[t]{@{}c@{}}7.508{\tiny$\pm$0.013}\\7.371{\tiny$\pm$0.001}\end{tabular} & \begin{tabular}[t]{@{}c@{}}7.456{\tiny$\pm$0.008}\\7.375{\tiny$\pm$0.001}\end{tabular} & \begin{tabular}[t]{@{}c@{}}7.878{\tiny$\pm$0.017}\\7.358{\tiny$\pm$0.002}\end{tabular} & \begin{tabular}[t]{@{}c@{}}7.274{\tiny$\pm$0.006}\\\textbf{7.224}{\tiny$\pm$0.002}\end{tabular} & \begin{tabular}[t]{@{}c@{}}7.293{\tiny$\pm$0.007}\\7.258{\tiny$\pm$0.001}\end{tabular} & \begin{tabular}[t]{@{}c@{}}7.754{\tiny$\pm$0.033}\\7.369{\tiny$\pm$0.004}\end{tabular} & \begin{tabular}[t]{@{}c@{}}7.980{\tiny$\pm$0.005}\\7.444{\tiny$\pm$0.008}\end{tabular} & \begin{tabular}[t]{@{}c@{}}7.686{\tiny$\pm$0.028}\\7.560{\tiny$\pm$0.117}\end{tabular} \\
\specialrule{0.2pt}{0pt}{0pt}
healthcare insurance expenses & \begin{tabular}[t]{@{}c@{}}{\tiny ICL}\\{\tiny SFT}\end{tabular} & \begin{tabular}[t]{@{}c@{}}4812{\tiny$\pm$148}\\4718{\tiny$\pm$121}\end{tabular} & \begin{tabular}[t]{@{}c@{}}4484{\tiny$\pm$158}\\4486{\tiny$\pm$147}\end{tabular} & \begin{tabular}[t]{@{}c@{}}4488{\tiny$\pm$163}\\4617{\tiny$\pm$172}\end{tabular} & \begin{tabular}[t]{@{}c@{}}4414{\tiny$\pm$167}\\4463{\tiny$\pm$167}\end{tabular} & \begin{tabular}[t]{@{}c@{}}4441{\tiny$\pm$161}\\4420{\tiny$\pm$152}\end{tabular} & \begin{tabular}[t]{@{}c@{}}4451{\tiny$\pm$157}\\\textbf{4360}{\tiny$\pm$156}\end{tabular} & \begin{tabular}[t]{@{}c@{}}4466{\tiny$\pm$152}\\4446{\tiny$\pm$150}\end{tabular} & \begin{tabular}[t]{@{}c@{}}4435{\tiny$\pm$160}\\4538{\tiny$\pm$180}\end{tabular} \\
\specialrule{0.2pt}{0pt}{0pt}
houses & \begin{tabular}[t]{@{}c@{}}{\tiny ICL}\\{\tiny SFT}\end{tabular} & \begin{tabular}[t]{@{}c@{}}0.201{\tiny$\pm$0.000}\\0.193{\tiny$\pm$0.000}\end{tabular} & \begin{tabular}[t]{@{}c@{}}0.201{\tiny$\pm$0.001}\\0.193{\tiny$\pm$0.000}\end{tabular} & \begin{tabular}[t]{@{}c@{}}0.194{\tiny$\pm$0.000}\\0.188{\tiny$\pm$0.000}\end{tabular} & \begin{tabular}[t]{@{}c@{}}0.181{\tiny$\pm$0.000}\\\textbf{0.180}{\tiny$\pm$0.000}\end{tabular} & \begin{tabular}[t]{@{}c@{}}0.183{\tiny$\pm$0.000}\\0.182{\tiny$\pm$0.000}\end{tabular} & \begin{tabular}[t]{@{}c@{}}0.197{\tiny$\pm$0.000}\\0.187{\tiny$\pm$0.000}\end{tabular} & \begin{tabular}[t]{@{}c@{}}0.240{\tiny$\pm$0.001}\\0.206{\tiny$\pm$0.001}\end{tabular} & \begin{tabular}[t]{@{}c@{}}0.191{\tiny$\pm$0.001}\\0.186{\tiny$\pm$0.000}\end{tabular} \\
\specialrule{0.2pt}{0pt}{0pt}
miami housing & \begin{tabular}[t]{@{}c@{}}{\tiny ICL}\\{\tiny SFT}\end{tabular} & \begin{tabular}[t]{@{}c@{}}86917{\tiny$\pm$285}\\84154{\tiny$\pm$1648}\end{tabular} & \begin{tabular}[t]{@{}c@{}}80950{\tiny$\pm$669}\\84388{\tiny$\pm$408}\end{tabular} & \begin{tabular}[t]{@{}c@{}}81312{\tiny$\pm$241}\\81250{\tiny$\pm$189}\end{tabular} & \begin{tabular}[t]{@{}c@{}}75951{\tiny$\pm$124}\\75455{\tiny$\pm$217}\end{tabular} & \begin{tabular}[t]{@{}c@{}}77492{\tiny$\pm$352}\\74972{\tiny$\pm$291}\end{tabular} & \begin{tabular}[t]{@{}c@{}}79035{\tiny$\pm$205}\\74846{\tiny$\pm$879}\end{tabular} & \begin{tabular}[t]{@{}c@{}}92774{\tiny$\pm$688}\\81437{\tiny$\pm$697}\end{tabular} & \begin{tabular}[t]{@{}c@{}}75199{\tiny$\pm$152}\\\textbf{74120}{\tiny$\pm$818}\end{tabular} \\
\specialrule{0.2pt}{0pt}{0pt}
physiochemical protein & \begin{tabular}[t]{@{}c@{}}{\tiny ICL}\\{\tiny SFT}\end{tabular} & \begin{tabular}[t]{@{}c@{}}3.385{\tiny$\pm$0.012}\\3.162{\tiny$\pm$0.004}\end{tabular} & \begin{tabular}[t]{@{}c@{}}3.073{\tiny$\pm$0.011}\\3.009{\tiny$\pm$0.001}\end{tabular} & \begin{tabular}[t]{@{}c@{}}2.989{\tiny$\pm$0.003}\\2.920{\tiny$\pm$0.009}\end{tabular} & \begin{tabular}[t]{@{}c@{}}2.863{\tiny$\pm$0.005}\\\textbf{2.845}{\tiny$\pm$0.001}\end{tabular} & \begin{tabular}[t]{@{}c@{}}2.912{\tiny$\pm$0.004}\\2.870{\tiny$\pm$0.004}\end{tabular} & \begin{tabular}[t]{@{}c@{}}3.031{\tiny$\pm$0.002}\\2.944{\tiny$\pm$0.002}\end{tabular} & \begin{tabular}[t]{@{}c@{}}4.526{\tiny$\pm$0.010}\\3.448{\tiny$\pm$0.008}\end{tabular} & \begin{tabular}[t]{@{}c@{}}3.372{\tiny$\pm$0.033}\\3.299{\tiny$\pm$0.027}\end{tabular} \\
\specialrule{0.2pt}{0pt}{0pt}
qsar fish toxicity & \begin{tabular}[t]{@{}c@{}}{\tiny ICL}\\{\tiny SFT}\end{tabular} & \begin{tabular}[t]{@{}c@{}}0.867{\tiny$\pm$0.025}\\0.868{\tiny$\pm$0.023}\end{tabular} & \begin{tabular}[t]{@{}c@{}}0.857{\tiny$\pm$0.021}\\0.857{\tiny$\pm$0.020}\end{tabular} & \begin{tabular}[t]{@{}c@{}}0.850{\tiny$\pm$0.022}\\0.875{\tiny$\pm$0.024}\end{tabular} & \begin{tabular}[t]{@{}c@{}}\textbf{0.840}{\tiny$\pm$0.023}\\0.843{\tiny$\pm$0.021}\end{tabular} & \begin{tabular}[t]{@{}c@{}}0.844{\tiny$\pm$0.025}\\0.851{\tiny$\pm$0.027}\end{tabular} & \begin{tabular}[t]{@{}c@{}}0.847{\tiny$\pm$0.025}\\0.843{\tiny$\pm$0.024}\end{tabular} & \begin{tabular}[t]{@{}c@{}}0.858{\tiny$\pm$0.022}\\0.878{\tiny$\pm$0.028}\end{tabular} & \begin{tabular}[t]{@{}c@{}}0.851{\tiny$\pm$0.026}\\0.862{\tiny$\pm$0.028}\end{tabular} \\
\specialrule{0.2pt}{0pt}{0pt}
qsar tid 11 & \begin{tabular}[t]{@{}c@{}}{\tiny ICL}\\{\tiny SFT}\end{tabular} & \begin{tabular}[t]{@{}c@{}}0.908{\tiny$\pm$0.006}\\0.849{\tiny$\pm$0.007}\end{tabular} & \begin{tabular}[t]{@{}c@{}}0.850{\tiny$\pm$0.006}\\0.816{\tiny$\pm$0.002}\end{tabular} & \begin{tabular}[t]{@{}c@{}}0.813{\tiny$\pm$0.004}\\0.812{\tiny$\pm$0.002}\end{tabular} & \begin{tabular}[t]{@{}c@{}}0.805{\tiny$\pm$0.006}\\\textbf{0.771}{\tiny$\pm$0.002}\end{tabular} & \begin{tabular}[t]{@{}c@{}}0.815{\tiny$\pm$0.002}\\0.788{\tiny$\pm$0.002}\end{tabular} & \begin{tabular}[t]{@{}c@{}}0.886{\tiny$\pm$0.008}\\0.825{\tiny$\pm$0.005}\end{tabular} & \begin{tabular}[t]{@{}c@{}}1.374{\tiny$\pm$0.010}\\1.023{\tiny$\pm$0.037}\end{tabular} & \begin{tabular}[t]{@{}c@{}}1.014{\tiny$\pm$0.001}\\1.074{\tiny$\pm$0.061}\end{tabular} \\
\specialrule{0.2pt}{0pt}{0pt}
superconductivity & \begin{tabular}[t]{@{}c@{}}{\tiny ICL}\\{\tiny SFT}\end{tabular} & \begin{tabular}[t]{@{}c@{}}9.485{\tiny$\pm$0.007}\\9.475{\tiny$\pm$0.004}\end{tabular} & \begin{tabular}[t]{@{}c@{}}9.242{\tiny$\pm$0.008}\\9.231{\tiny$\pm$0.001}\end{tabular} & \begin{tabular}[t]{@{}c@{}}9.013{\tiny$\pm$0.012}\\9.067{\tiny$\pm$0.037}\end{tabular} & \begin{tabular}[t]{@{}c@{}}8.913{\tiny$\pm$0.018}\\8.748{\tiny$\pm$0.021}\end{tabular} & \begin{tabular}[t]{@{}c@{}}9.000{\tiny$\pm$0.029}\\\textbf{8.743}{\tiny$\pm$0.023}\end{tabular} & \begin{tabular}[t]{@{}c@{}}8.980{\tiny$\pm$0.004}\\8.815{\tiny$\pm$0.084}\end{tabular} & \begin{tabular}[t]{@{}c@{}}13.4{\tiny$\pm$0.1}\\10.1{\tiny$\pm$0.0}\end{tabular} & \begin{tabular}[t]{@{}c@{}}9.576{\tiny$\pm$0.020}\\9.363{\tiny$\pm$0.073}\end{tabular} \\
\specialrule{0.2pt}{0pt}{0pt}
wine quality & \begin{tabular}[t]{@{}c@{}}{\tiny ICL}\\{\tiny SFT}\end{tabular} & \begin{tabular}[t]{@{}c@{}}0.682{\tiny$\pm$0.005}\\0.591{\tiny$\pm$0.001}\end{tabular} & \begin{tabular}[t]{@{}c@{}}0.620{\tiny$\pm$0.002}\\0.583{\tiny$\pm$0.001}\end{tabular} & \begin{tabular}[t]{@{}c@{}}0.584{\tiny$\pm$0.000}\\0.588{\tiny$\pm$0.004}\end{tabular} & \begin{tabular}[t]{@{}c@{}}\textbf{0.578}{\tiny$\pm$0.001}\\\textbf{0.578}{\tiny$\pm$0.001}\end{tabular} & \begin{tabular}[t]{@{}c@{}}0.580{\tiny$\pm$0.001}\\0.580{\tiny$\pm$0.000}\end{tabular} & \begin{tabular}[t]{@{}c@{}}0.587{\tiny$\pm$0.001}\\0.583{\tiny$\pm$0.001}\end{tabular} & \begin{tabular}[t]{@{}c@{}}0.663{\tiny$\pm$0.001}\\0.595{\tiny$\pm$0.001}\end{tabular} & \begin{tabular}[t]{@{}c@{}}0.629{\tiny$\pm$0.006}\\0.585{\tiny$\pm$0.002}\end{tabular} \\
\bottomrule
\end{tabular}

\end{table}

\FloatBarrier

\section{Implementation and Compute Details}
\label{app:compute}
\paragraph{Fine-tuning hyperparameters.}\label{app:hyperparameters} Table~\ref{tab:hyperparameters} lists the settings used for all models, taken from the official fine-tuning implementations in the \texttt{tabpfn}\footnote{\url{https://github.com/PriorLabs/TabPFN}} and \texttt{tabicl}\footnote{\url{https://github.com/soda-inria/tabicl}} packages. In our experiments, hyperparameter tuning on validation data did not improve test performance over these defaults.

\begin{table}[!ht]
\caption{\textbf{Fine-tuning hyperparameters}, shared by all models.}
\label{tab:hyperparameters}
\centering
\footnotesize
\begin{tabular}{ll}
\toprule
Setting & Value \\
\midrule
Optimizer & AdamW \\
Learning rate & $10^{-5}$ \\
Weight decay & 0.01 \\
Gradient clipping (norm) & 1.0 \\
Learning-rate schedule & linear warmup over 10\% of steps, then cosine decay \\
Epochs & 100, no early stopping \\
Rows per fine-tuning step & 10,000 \\
Query share per step & 0.2 \\
Estimators during fine-tuning and validation & 2 \\
Validation split of $D_{\mathrm{train}}$ & 10\% \\
Checkpoint for evaluation & best validation score \\
\bottomrule
\end{tabular}
\end{table}

\noindent\begin{minipage}[t]{0.51\linewidth}
\vspace{0pt}
\paragraph{Compute.} Each run used a single GPU on a Slurm cluster with mixed hardware, mostly NVIDIA A100 GPUs. Based on row count, feature count and memory use in pilot runs, 19 small datasets ran on any available GPU, 20 medium datasets requested 40\,GB and 16 large or wide datasets 80\,GB of GPU memory. Table~\ref{tab:cost} summarizes the compute used for each model.
\end{minipage}\hfill
\begin{minipage}[t]{0.465\linewidth}
\vspace{0pt}
\centering
\vspace{-\abovecaptionskip}
\captionof{table}{\textbf{Compute per model} over all datasets.}
\label{tab:cost}
\footnotesize
\setlength{\tabcolsep}{4pt}
\begin{tabular}{lcc}
\toprule
Model & GPU-hours & Longest run (h) \\
\midrule
TabPFNv2 & 101 & 6.9 \\
TabPFN-2.5 & 45 & 2.7 \\
TabPFN-3 & 26 & 1.0 \\
TabPFN-3.5 & 37 & 1.1 \\
TabPFN-3.5-Fast & 25 & 0.9 \\
TabICLv2 & 23 & 1.3 \\
Mitra & 75 & 5.1 \\
Mitra-v2 & 103 & 5.7 \\
\bottomrule
\end{tabular}
\end{minipage}

\paragraph{Software versions.} TabPFNv2 and TabPFN-2.5 ran with version 8.0.3 of the \texttt{tabpfn} package, while TabPFN-3 and TabPFN-3.5 require version 9.2. Pilot runs of TabPFN-2.5 with version 9.2 showed essentially unchanged scores, so we keep the existing TabPFNv2 and TabPFN-2.5 runs under version 8.0.3 instead of rerunning them with version 9.2. Mitra-v2 runs through the same fine-tuning code as Mitra and decodes its regression predictions as the mean over its 1,000 target bins.

\end{document}